\documentclass{article}

\PassOptionsToPackage{numbers,compress}{natbib}
\usepackage[main,final]{neurips_2026}

\usepackage[utf8]{inputenc} 
\usepackage[T1]{fontenc}    
\usepackage{hyperref}       
\usepackage{url}            
\usepackage{booktabs}       
\usepackage{amsfonts}       
\usepackage{nicefrac}       
\usepackage{microtype}      
\usepackage{xcolor}         
\usepackage{amsmath,amssymb,amsthm,mathtools,bm}
\usepackage{enumitem}
\usepackage{booktabs}
\usepackage{microtype}
\usepackage{graphicx}
\usepackage{mathtools}
\usepackage{wrapfig}
\usepackage{caption}
\usepackage{longtable}
\usepackage{array}
\newcommand{\Pa}{\mathrm{Pa}}
\newcommand{\din}{d_{\mathrm{in}}}
\newcommand{\out}{\mathrm{out}}

\newcommand{\tr}{\operatorname{tr}}

\theoremstyle{plain}

\newtheorem{proposition}{Proposition}
\newtheorem{lemma}{Lemma}

\theoremstyle{definition}
\newtheorem{definition}{Definition}
\newtheorem{assumption}{Assumption}

\theoremstyle{remark}

\newcolumntype{L}[1]{>{\raggedright\arraybackslash}p{#1}}
\title{A Unified Merge Calculus for Learning-Rate Scaling on Neural Computation Graphs}

\author{%
  \textbf{Haosong Zhang}$^{1,2}$\thanks{Equal contribution.}\quad
  \textbf{Shenxi Wu}$^{3}$\footnotemark[1]\quad
  \textbf{Zhiyuan Che}$^{1}$\\
  \textbf{Xi Chen}$^{2}$\quad
  \textbf{Wei Lin}$^{1}$\thanks{Corresponding authors: Wei Lin,
\href{mailto:wlin@fudan.edu.cn}{\nolinkurl{wlin@fudan.edu.cn}};
Yichi Zhang,
\href{mailto:zhangyichi@stern.nyu.edu}{\nolinkurl{zhangyichi@stern.nyu.edu}}.}\quad
  \textbf{Yichi Zhang}$^{2}$\footnotemark[2]\\
  {\normalfont $^{1}$Fudan University\quad $^{2}$New York University}\\
  {\normalfont $^{3}$The Chinese University of Hong Kong}%
}

\begin{document}

\maketitle
\setcounter{footnote}{0}

\begin{abstract}
Learning-rate selection is one of the most consequential and repeatedly tuned decisions in modern deep learning, and the ability to transfer it quickly across widths, depths, and architectures can substantially reduce the cost of scaling new models. Existing transfer laws explain width through maximal-update parameterization and depth through depth-based scaling laws, but many modern architectures are better described as neural computation graphs with heterogeneous merge rules rather than by depth alone. We develop a unified merge calculus for learning-rate scaling on such graphs. Its central object is a graph-aware complexity coefficient that combines local merge semantics with global path structure and induces a $-1/2$ power law for the target learning-rate scale. We further show that depth alone is generally insufficient once merge semantics vary across architecture families. We validate the framework on controlled graph families and lightweight representative architectures covering uniform sum, residual-aware sum, concat, weighted fusion, and hybrid designs. Across these settings, the resulting graph coefficients organize optimal learning rates more effectively than depth alone and support practical learning-rate transfer.
\end{abstract}

\section{Introduction}
\label{sec:introduction}

Training modern deep networks is increasingly expensive, so reliable hyperparameter transfer is preferable to repeated tuning from scratch. This is especially true for learning rate selection, which often dominates the cost of scaling a model to a new width, depth, or architecture. Recent theory has therefore focused on identifying structural quantities that predict stable update scales, so that a learning rate chosen on a smaller or simpler model can be transferred to a larger one. On the width axis, the central recent development is Maximal Update Parametrization ($\mu$P), which explains why many hyperparameters, especially the learning rate, can transfer predictably across width once update magnitudes are aligned \citep{yang2021tensor}.

Depth introduces a different scaling axis. Even in simple ReLU networks, the maximal-update learning rate has a nontrivial depth dependence \citep{jelassi2023depth}. Recent work extended this viewpoint from sequential models to non-recurrent multi-path architectures, including CNNs, ResNets, and Transformers \citep{wu2026hyperparameter}. However, many modern architectures are not well described by depth alone. They are better viewed as neural computation graphs with heterogeneous merge rules, such as residual addition, concatenative skips, multi-scale fusion, and hybrid aggregation. This motivates the question addressed in this paper: how should learning-rate scaling be written when the primary architectural object is not a single depth variable, but a computation graph with explicit merge semantics?

\begin{figure}[h]
    \vspace{-8pt}
    \centering
    \includegraphics[width=0.95\linewidth]{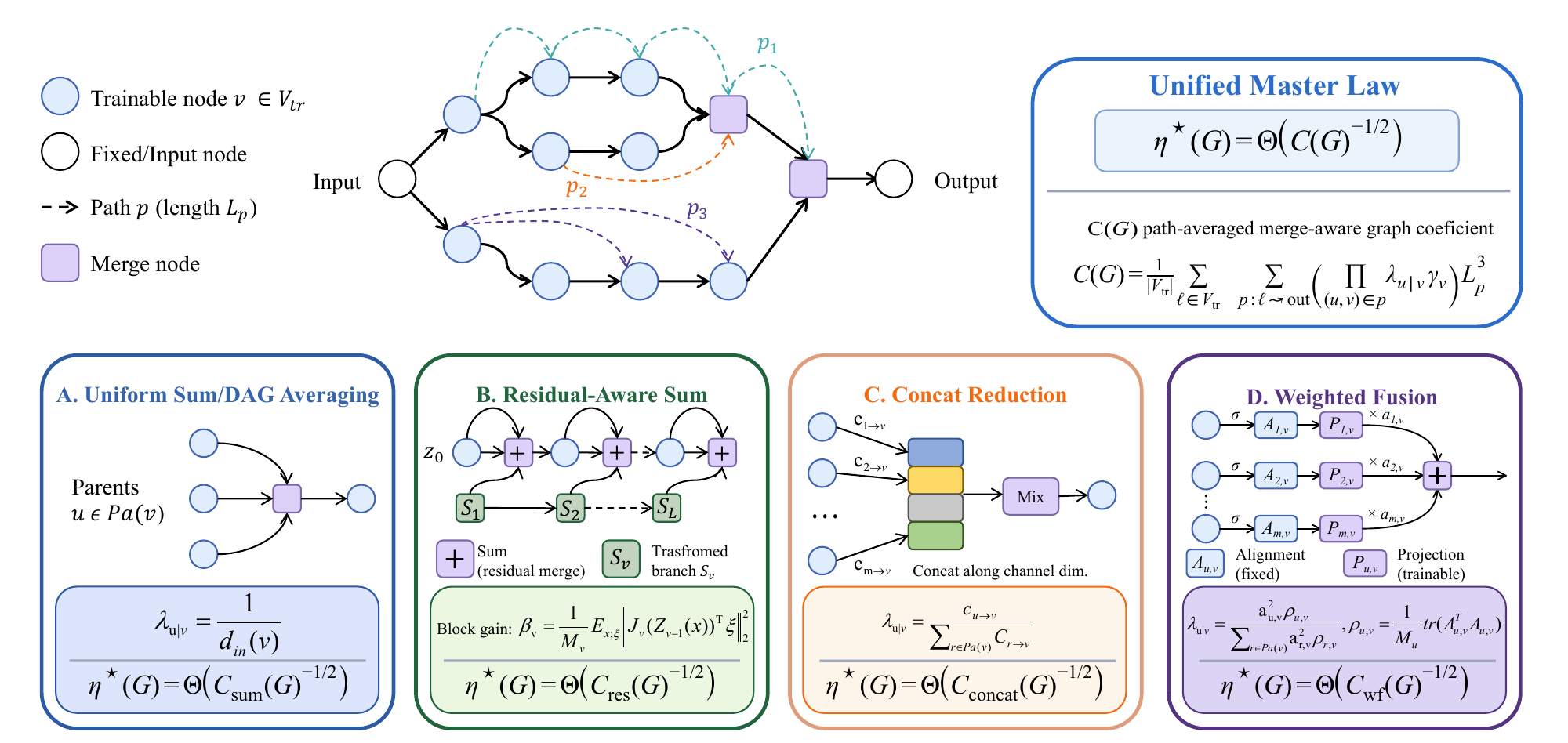}
    \caption{\textbf{Overview of the merge-aware graph view.} Top: a neural computation graph with trainable nodes, merge nodes, and output paths. Bottom: representative merge rules and their induced local weights.}
    \label{fig:intro-overview}
    \vspace{-8pt}
\end{figure}

This paper takes the computation graph itself as the primary object. A key observation is that, once a node receives multiple parent representations, the way these representations are combined affects the first-step update scale. Additive skip connections, channel concatenation, and explicitly weighted fusion all combine parent features differently, even when the surrounding depth is similar. We refer to this local combination rule as the node's merge semantics. Figure~\ref{fig:intro-overview} summarizes this perspective.

Making merge semantics explicit leads to a single graph-aware complexity coefficient, denoted by $\mathcal C(G)$, which aggregates local merge weights, initialization-time branch gains where required, and global path structure into one quantity. Under the stated initialization and first-step assumptions, the target maximal-update learning-rate scale follows a graph-aware power law with exponent $-1/2$ in this coefficient. This viewpoint closes the gap between depth-based scaling laws and architecture-aware graph analysis, and turns learning-rate selection for new architectures into a principled transfer problem: instead of repeating architecture-specific learning-rate sweeps from scratch, one may use a reference-calibrated empirical predictor for new computation graphs within the same model family, with its accuracy assessed experimentally.

Our contributions are as follows:
\begin{itemize}
    \item We introduce a unified merge calculus for learning-rate scaling on neural computation graphs, with a master graph coefficient that governs the target learning-rate scale.
    \item We derive merge-specific local laws for uniform sum, residual-aware sum, concat, and weighted fusion, and show how these induce graph-level coefficients under a common framework.
    \item We provide cross-family evidence that depth alone is insufficient once merge semantics vary across architectures, and that graph-aware complexity provides a more informative predictor of optimal learning rates.
    \item We validate the resulting scaling laws on controlled graph families and representative lightweight architectures, and study how the induced graph coefficients support practical learning-rate transfer.
\end{itemize}

\paragraph{Organization.}
Sec.~\ref{sec:related-work} reviews related work, and Sec.~\ref{sec:setup} introduces the graph notation and learning-rate target. Sec.~\ref{sec:merge-calculus} develops the master merge-aware coefficient and its uniform-sum, residual-aware, concat, and weighted-fusion instantiations. Sec.~\ref{sec:experiments} presents the empirical validation, while Table~\ref{tab:notation} summarizes notation and Appendix~\ref{app:more-experiments} reports additional scaling and transfer tables.

\section{Related Works}
\label{sec:related-work}

\noindent\textbf{From maximal updates to depth-based learning-rate laws.}
A long line of work studies how parameterization, initialization, and learning rate determine stable training dynamics. Classical scaling rules control forward and backward variance through fan-in or fan-in/fan-out choices \citep{lecun1998efficient,glorot2010understanding,he2015delving}, while infinite-width and lazy-training analyses characterize when updates remain kernel-like or produce feature learning \citep{jacot2018neural,chizat2019lazy}. Tensor Programs V demonstrated zero-shot hyperparameter transfer across width under Maximal Update Parametrization ($\mu$P), which aligns update magnitudes across model scales \citep{yang2021tensor}. Subsequent work connected such transfer to feature-learning speed and infinite-depth parameterizations \citep{chizat2024feature,yang2023feature}. Depth introduces a different scaling axis: for ReLU MLPs, \citet{jelassi2023depth} showed that the maximal-update learning rate depends on depth, and related studies analyzed residual depth limits, deep linear dynamics, and early-training phase diagrams \citep{bordelon2024depthwise,bordelon2025deep,kalra2023phase}. Our earlier work~\citep{wu2026hyperparameter} derived depth-based learning-rate laws for CNNs, ResNets, and Transformers using an architecture-dependent effective depth, which counts sequential update-bearing units and absorbs fixed local structure into constants. Building on its network-level maximal-update viewpoint, we explicitly retain parent connectivity, local merge weights, and branch gains in a graph-level coefficient.

\noindent\textbf{Architecture-aware and DAG-aware scaling.}
The need to account for architecture is also visible in initialization and stability theory. Mean-field and dynamical-isometry analyses show that depth scales, Jacobian spectra, convolutional structure, and residual scaling can determine whether signals and gradients remain well conditioned \citep{saxe2014exact,poole2016exponential,schoenholz2017deep,pennington2017resurrecting,xiao2018dynamical}. Practical deep-network recipes likewise modify initialization, residual branches, or normalization placement, as in residual initialization, Fixup, SkipInit, ReZero, Pre-LN analysis, and DeepNorm \citep{taki2017deep,zhang2019fixup,de2020batch,bachlechner2021rezero,xiong2020layer,wang2024deepnet}. The broader use of DAG cells in architecture search further highlights the role of graph topology \citep{ying2019nasbench101,dong2020nasbench201}. More directly, \citet{chen2024principled} derive topology-aware initialization and learning-rate scaling for DAG-structured ReLU MLPs and CNNs, including irregular connectivity. Their learning-rate statistic aggregates cubed nonlinear depths over input-to-output paths, with node in-degree also entering initialization. Our construction instead averages downstream path contributions over trainable source nodes and weights them by normalized parent influences at merge nodes. For residual blocks, it preserves the identity shortcut and incorporates measured transformed-branch Jacobian gains at initialization.

\noindent\textbf{Representative merge-centric architectures.}
Several standard architecture families instantiate the merge types considered here. In the additive family, Highway Networks, ResNets, identity-mapping ResNets, Wide ResNets, and ResNeXt rely on skip or aggregated residual paths, with ResNeXt serving as a canonical multi-branch additive representative through its split-transform-sum design \citep{srivastava2015highway,he2016deep,he2016identity,zagoruyko2016wide,xie2017resnext}. In the concatenation family, Inception-style modules concatenate parallel transformations, DenseNet repeatedly concatenates previous features, and U-Net uses encoder--decoder skip concatenation as a standard segmentation design \citep{szegedy2015going,huang2017densely,ronneberger2015unet}. In the multi-scale fusion family, FPN constructs feature pyramids through lateral and top-down fusion, PANet and NAS-FPN enrich cross-scale paths, and EfficientDet introduces BiFPN as a practical weighted-fusion design \citep{lin2017feature,liu2018path,tan2020efficientdet}. These examples serve as literature anchors for addition, concatenation, and weighted fusion rather than as an exhaustive model checklist.

\noindent\textbf{Hybrid local/global computation graphs.}
Graph and attention architectures provide another source of merge heterogeneity. Message-passing GNNs aggregate local neighborhood information, with GCN, GAT, and the MPNN framework giving common local aggregation templates \citep{kipf2017semi,velickovic2018graph,gilmer2017neural}. Transformers supply global attention modules that are often combined with residual and feed-forward branches \citep{vaswani2017attention}. Hybrid graph Transformers make this mixture explicit: GraphTrans applies a permutation-invariant Transformer module after a standard GNN module, while GraphGPS combines local message passing with global attention in each scalable graph Transformer layer \citep{wu2022graphtrans,rampasek2022recipe}; related Graphormer-style models further stress the importance of structural encodings when global attention is applied to graphs \citep{ying2021graphormer}. Such models show that local aggregation, global attention, residual addition, concatenation, and weighted fusion often coexist, motivating a merge calculus in which merge semantics are encoded explicitly rather than collapsed into depth alone.

\section{Setup}
\label{sec:setup}

\paragraph{Neural computation graphs.}
We represent a feedforward architecture by a directed acyclic graph
$G=(V,E)$ whose nodes represent computational blocks or boundaries and
whose edges encode forward dependencies. Let $V_{\mathrm{tr}}\subseteq V$
be the set of nodes whose block parameters are included in the optimizer
step. The input $0$ and output $\mathrm{out}$ are nontrainable boundaries.
For any $v\in V$, let $\mathrm{Pa}(v):=\{u\in V:(u,v)\in E\}$ be its parent set.

\paragraph{Paths and local merge weights.}
For a trainable source $\ell\in V_{\mathrm{tr}}$, write
$p:\ell\rightsquigarrow\mathrm{out}$ for a directed path to the output.
Its length $L_p:=|p\cap V_{\mathrm{tr}}|$ counts the trainable nodes on $p$,
including $\ell$. For each $v$ with a nonempty parent set, we associate
normalized local merge weights
\[
\lambda_{u\mid v}\geq 0,\qquad
\sum_{u\in\mathrm{Pa}(v)}\lambda_{u\mid v}=1.
\]
Here $\lambda_{u\mid v}$ describes the relative contribution of parent $u$
to second-moment propagation at $v$. Section~\ref{sec:merge-calculus}
specifies these weights for different merge rules.

\paragraph{Learning-rate target.}
Following the maximal-update viewpoint in $\mu$P~\citep{yang2021tensor}
and its depth-based formulation for ReLU networks~\citep{jelassi2023depth},
we consider one SGD step from initialization with learning rate $\eta$
and minibatch $B$. For each $v\in V_{\mathrm{tr}}$, fix a coordinate $i_v$
and let $\Delta^B z_{i_v}^{(v)}(x;\eta)$ be its change at the same input
$x$ before and after the step. Define
\[
S_v(\eta):=\mathbb{E}\!\left[\bigl(\Delta^B z_{i_v}^{(v)}(x;\eta)\bigr)^2\right],
\qquad
\bar S(\eta):=\frac{1}{|V_{\mathrm{tr}}|}\sum_{v\in V_{\mathrm{tr}}} S_v(\eta).
\]
The expectation follows the initialization and data-sampling conventions
of the model family (Appendix~\ref{app:common-update-conventions}).
Adopting the network-level averaging perspective of~\citet{wu2026hyperparameter},
we study the theoretical target scale $\eta^\star$ satisfying%
\footnote{For a graph family $\{G_s\}_{s\geq1}$, $\Theta(1)$ denotes
positive lower and upper bounds independent of $s$ for all sufficiently
large $s$. See Appendix~\ref{app:conditional-cubic-reduction} for
reference calibration.}
\[
\bar S(\eta^\star)=\Theta(1).
\]
Section~\ref{sec:experiments} tests the predicted scaling against learning
rates selected by training loss over short training windows.

\section{A Unified Merge Calculus on Neural Computation Graphs}
\label{sec:merge-calculus}

We describe merge semantics through two local quantities: normalized
parent weights, which distribute influence among incoming branches, and
nodewise gains, which determine the overall propagation of second
moments. We first combine these quantities into a graph coefficient
(Sec.~\ref{subsec:master-formula}), then specialize it to uniform sum,
residual-aware sum, concat, and weighted fusion
(Secs.~\ref{subsec:uniform-sum-dag}--\ref{subsec:weighted-fusion}).
Conditional extensions to normalization are given in
Appendix~\ref{app:normalization-scope}.

\subsection{Master Formula for Merge-Aware Learning-Rate Scaling}
\label{subsec:master-formula}

\paragraph{Local weights and gains.}
Let $\mathcal J_v$ denote the normalized Jacobian overlap of upstream
perturbations (Appendix~\ref{app:common-update-conventions}).
The scalar merge calculus uses the closure
\begin{equation}
\mathcal J_v(\mu_1,\mu_2)
=\gamma_v\sum_{u\in\mathrm{Pa}(v)}
\lambda_{u\mid v}\mathcal J_u(\mu_1,\mu_2)
+\varepsilon_v(\mu_1,\mu_2),
\label{eq:master-overlap-recursion}
\end{equation}
where $\gamma_v\geq0$, $\lambda_{u\mid v}\geq0$, and
$\sum_u\lambda_{u\mid v}=1$.
The weights describe relative parent influence, while $\gamma_v$
retains the total propagation gain; $\varepsilon_v$ collects closure
errors, including cross-branch terms.

\paragraph{Graph coefficient.}
For $p=(v_0=\ell,v_1,\ldots,v_k=\mathrm{out})$, let
$p^+=\{v_1,\ldots,v_k\}$ be the set of receiving nodes along $p$.
Define
\[
\omega(p):=
\left(\prod_{(u,v)\in p}\lambda_{u\mid v}\right)
\left(\prod_{v\in p^+}\gamma_v\right),
\]
and the merge-aware coefficient
\begin{equation}
\mathcal C(G)
:=\frac{1}{|V_{\mathrm{tr}}|}
\sum_{\ell\in V_{\mathrm{tr}}}
\sum_{p:\ell\rightsquigarrow\mathrm{out}}
\omega(p)L_p^3.
\label{eq:graph-coefficient}
\end{equation}
The gain product in $\omega(p)$ starts after $\ell$, which is included
in $L_p$. Fixed-operator and terminal gains enter $\omega(p)$ under the
conventions in Appendix~\ref{app:common-update-conventions}.

\begin{proposition}[Master graph law]
\label{prop:master-formula}
Consider a graph family $\{G_s\}_{s\geq1}$ with width-stable
initialization, a fixed block convention, and $0<\mathcal C(G_s)<\infty$.
Assume \eqref{eq:master-overlap-recursion} and, independently, the
cubic first-step update-budget reduction of
Appendix~\ref{app:conditional-cubic-reduction}, with constants uniform
over $s$, sources, and paths, and accumulated remainder
$r_s(\eta)=o(\eta^2\mathcal C(G_s))$ uniformly in the target
learning-rate regime. Then
\[
\bar S(\eta;G_s)=\Theta\!\left(\eta^2\mathcal C(G_s)\right),
\qquad
\eta^\star(G_s)=\Theta\!\left(\mathcal C(G_s)^{-1/2}\right),
\]
where the latter follows from
$\bar S(\eta^\star;G_s)=\Theta(1)$, with implicit constants
independent of $s$.
\end{proposition}

\paragraph{Proof.}
See Appendix~\ref{app:conditional-cubic-reduction} for the full
conditions and proof. Here $\Theta$ denotes uniform two-sided bounds;
the accuracy of reference-calibrated transfer is evaluated empirically.

\subsection{Uniform Sum and Generic DAG Averaging}
\label{subsec:uniform-sum-dag}

Uniform sum provides the unit-gain reference case. For each receiving
node $v$, let
$d_{\mathrm{in}}(v):=|\mathrm{Pa}(v)|$.
Under the closure below, fan-in normalization~\citep{he2015delving}
gives equal parent coefficients in the second-moment recursion.

\begin{proposition}[Uniform-sum local law]
\label{prop:uniform-sum-dag}
Assume the hypotheses of Proposition~\ref{prop:master-formula} and
the uniform-sum initialization and closure of Appendix~\ref{app:proof-uniform-sum},
with the same normalized closure or a single-parent identity at the
output. Then the leading local factors are
\[
\gamma_v=1,
\qquad
\lambda_{u\mid v}=\frac{1}{d_{\mathrm{in}}(v)},
\quad u\in\mathrm{Pa}(v).
\]
Consequently, \eqref{eq:graph-coefficient} becomes
\[
\mathcal C_{\mathrm{sum}}(G)
=
\frac{1}{|V_{\mathrm{tr}}|}
\sum_{\ell\in V_{\mathrm{tr}}}
\sum_{p:\ell\rightsquigarrow\mathrm{out}}
\left(
\prod_{v\in p\setminus\{\ell\}}
\frac{1}{d_{\mathrm{in}}(v)}
\right)L_p^3,
\]
and
\[
\eta^\star(G)
=\Theta\!\left(\mathcal C_{\mathrm{sum}}(G)^{-1/2}\right).
\]
\end{proposition}

\paragraph{Derivation.}
Appendix~\ref{app:proof-uniform-sum} derives the uniform-sum overlap
recursion. Substitution into \eqref{eq:graph-coefficient}, together with
the pathwise update conditions of Proposition~\ref{prop:master-formula},
gives the stated law. For a chain of $L$ trainable blocks with unit
gains and an identity terminal,
$\mathcal C_{\mathrm{sum}}=L^{-1}\sum_{j=1}^L j^3=\Theta(L^3)$,
so $\eta^\star=\Theta(L^{-3/2})$ under the same assumptions.

\subsection{Residual-Aware Sum}
\label{subsec:residual-aware-sum}

Consider a chain of $L=L(s)$ residual blocks,
\[
z^{(v)}=z^{(v-1)}+S_v\!\bigl(z^{(v-1)}\bigr),
\qquad v=1,\ldots,L,
\]
where $S_v:\mathbb R^{M_{v-1}}\to\mathbb R^{M_v}$ and
$M_v=M_{v-1}$ for the identity shortcut.
The transformed branch may contain multiple internal operations.
Its complete Jacobian, including any explicit branch or depth scaling,
is used below. The identity and transformed routes are two branches of
one graph parent, not two independently averaged parents.

\paragraph{Residual gain and coefficient.}
Let $J_v(z):=DS_v(z)$ and define, at initialization,
\[
\beta_v
:=\frac{1}{M_v}\mathbb E_{x,\xi}
\left\|J_v\!\bigl(z^{(v-1)}(x)\bigr)^\top\xi\right\|_2^2,
\qquad \xi\sim\mathcal N(0,I_{M_v}).
\]
Under the residual second-moment closure, the shortcut contributes one,
the transformed branch contributes $\beta_v$, and the mixed terms are
lower order. Thus the local factors are
\[
\lambda_{v-1\mid v}=1,
\qquad \gamma_v=1+\beta_v.
\]
With one trainable node per residual block and a unit-gain terminal,
the graph coefficient is
\[
\mathcal C_{\mathrm{res}}(G_s)
:=\frac{1}{L}\sum_{\ell=1}^{L}
\left(\prod_{j=\ell+1}^{L}(1+\beta_j)\right)
(L-\ell+1)^3.
\]

\begin{proposition}[Residual-aware chain law]
\label{prop:residual-aware-sum}
Assume the conditions of Proposition~\ref{prop:master-formula} and the
residual closure in Appendix~\ref{app:proof-residual-sum}, including
scalar closure of transformed-branch overlaps, negligible accumulated
shortcut--branch mixed terms, and well-defined, uniformly bounded gains
$\beta_v$. Then
\[
\eta^\star(G_s)
=\Theta\!\left(\mathcal C_{\mathrm{res}}(G_s)^{-1/2}\right).
\]
\end{proposition}

\paragraph{Derivation.}
Appendix~\ref{app:proof-residual-sum} gives the blockwise
$1+\beta_v$ overlap recursion. Unrolling it supplies the downstream
gain product, while the cubic update factor uses the pathwise
conditions of Proposition~\ref{prop:master-formula}.

A hybrid macro-block may instead be resolved into residual subblocks,
but its trainable-node set, path lengths, and gains must then all use
that same resolution. The coefficient is not asserted to be invariant
under arbitrary regrouping of blocks.

\subsection{Concat-to-Weighted-DAG Reduction}
\label{subsec:concat-reduction}

Concat induces width-weighted parent influence when aligned features
are followed by width-stable trainable mixing. The relevant widths are
those presented to the mixing layer, after alignment.

\begin{definition}[Concat node]
\label{def:concat-node}
For a trainable node $v$ with parents $\mathrm{Pa}(v)$, let
$\tilde z_{u\to v}(x)\in\mathbb R^{c_{u\to v}\times n_v}$
be the contribution of parent $u$ after alignment to a common
non-channel shape $n_v$. Here $c_{u\to v}\in\mathbb N$ is its
post-alignment channel count. The node forms
\[
\tilde z^{(v)}(x)
=\operatorname{Concat}_{u\in\mathrm{Pa}(v)}\tilde z_{u\to v}(x)
\in\mathbb R^{\left(\sum_{r\in\mathrm{Pa}(v)}c_{r\to v}\right)\times n_v},
\]
followed by a trainable mixing layer producing $z^{(v)}(x)$.
\end{definition}

\begin{proposition}[Concat reduction]
\label{prop:concat-reduction}
Assume the hypotheses of Proposition~\ref{prop:master-formula},
the concat closure of Appendix~\ref{app:proof-concat}, and a
single-parent identity terminal. The leading local factors are
\[
\gamma_v=1,
\qquad
\lambda_{u\mid v}
=\frac{c_{u\to v}}{\sum_{r\in\mathrm{Pa}(v)}c_{r\to v}},
\quad u\in\mathrm{Pa}(v),
\]
and
\[
\mathcal C_{\mathrm{concat}}(G)
:=\frac{1}{|V_{\mathrm{tr}}|}
\sum_{\ell\in V_{\mathrm{tr}}}
\sum_{p:\ell\rightsquigarrow\mathrm{out}}
\left(\prod_{(u,v)\in p}\lambda_{u\mid v}\right)L_p^3.
\]
Accordingly,
\[
\eta^\star(G)
=\Theta\!\left(\mathcal C_{\mathrm{concat}}(G)^{-1/2}\right).
\]
\end{proposition}

\paragraph{Derivation.}
The local width-weighted recursion is derived in
Appendix~\ref{app:proof-concat}; the graph-level relation follows under
the pathwise update conditions of Proposition~\ref{prop:master-formula}.

\subsection{Weighted Fusion}
\label{subsec:weighted-fusion}

Weighted fusion separates relative parent influence from total merge
gain. Consider fixed branch coefficients $a_{u,v}\in\mathbb R$,
fixed linear alignments
$A_{u,v}:\mathbb R^{M_u}\to\mathbb R^{\widetilde M_{u,v}}$,
and trainable projections
$P_{u,v}:\mathbb R^{\widetilde M_{u,v}}\to\mathbb R^{M_v}$.
The node map is
\[
z^{(v)}
=\sum_{u\in\mathrm{Pa}(v)}
a_{u,v}P_{u,v}A_{u,v}\sigma\!\bigl(z^{(u)}\bigr).
\]
Thus fixed alignment and trainable projection play distinct roles,
and the activation is part of the represented branch map.

\paragraph{Parent weights and nodewise gain.}
Define
\[
\rho_{u,v}:=\frac{1}{M_u}\operatorname{tr}(A_{u,v}^{\top}A_{u,v}),
\qquad
\Gamma_v:=\sum_{u\in\mathrm{Pa}(v)}a_{u,v}^2\rho_{u,v}>0.
\]
Under the projection/activation normalization and diagonal closure in
Appendix~\ref{app:proof-weighted-fusion}, the incoming overlap
coefficient is $a_{u,v}^2\rho_{u,v}$. This requires dimension-compatible
projection normalization; Appendix~\ref{app:proof-weighted-fusion}
spells out the correction for rectangular alignment with standard
fan-in projections. Its normalized factorization is
\[
\gamma_v=\Gamma_v,
\qquad
\lambda_{u\mid v}=\frac{a_{u,v}^2\rho_{u,v}}{\Gamma_v}.
\]
For a reduced graph of trainable fusion blocks with alignments absorbed
into branches and a unit-gain terminal, define
$p^\circ:=\{v_t\in V_{\mathrm{tr}}:1\leq t\leq k-1\}$
for $p=(v_0=\ell,\ldots,v_k=\mathrm{out})$.
These are the trainable receiving nodes strictly after the source.

\begin{proposition}[First-order weighted-fusion law]
\label{prop:weighted-fusion}
Assume the conditions of Proposition~\ref{prop:master-formula} and the weighted-fusion
closure in Appendix~\ref{app:proof-weighted-fusion}, including negligible
accumulated off-diagonal branch contributions. For the reduced graph
with the terminal convention above,
\[
\mathcal C_{\mathrm{wf}}(G)
:=\frac{1}{|V_{\mathrm{tr}}|}
\sum_{\ell\in V_{\mathrm{tr}}}
\sum_{p:\ell\rightsquigarrow\mathrm{out}}
\left(\prod_{(u,v)\in p}\lambda_{u\mid v}\right)
\left(\prod_{v\in p^\circ}\Gamma_v\right)L_p^3,
\]
\[
\text{and}\qquad
\eta^\star(G)
=\Theta\!\left(\mathcal C_{\mathrm{wf}}(G)^{-1/2}\right).
\]
\end{proposition}

\paragraph{Derivation and scope.}
Appendix~\ref{app:proof-weighted-fusion} derives the local recursion
with gain $\Gamma_v$; the graph law additionally uses the pathwise
update conditions of Proposition~\ref{prop:master-formula}.
The trainable set and branch map must agree with the optimizer and
implementation. Explicit fixed downstream operators, when present,
retain their gains through the general factor $\omega(p)$.

For two branch perturbations, the identity
\[
\|\delta h_1+\delta h_2\|_2^2
=\|\delta h_1\|_2^2+\|\delta h_2\|_2^2
+2\langle\delta h_1,\delta h_2\rangle
\]
shows why cross-branch interactions require a closure assumption:
all three terms are $O(\eta^2)$ when $\delta h_1,\delta h_2=O(\eta)$.
Neglecting the cross term is therefore a second-moment approximation,
not an omission justified solely by a higher order in the learning rate.

\section{Experiments}
\label{sec:experiments}

We evaluate graph-aware learning-rate scaling on concat, residual-aware
sum, and controlled weighted-fusion families, together with hybrid vision
models and causal language modeling. We vary structural parameters and
test whether the empirical learning-rate scale follows the predicted
$\mathcal C(G)^{-1/2}$ relation. On the same residual observations, we
also compare the residual-aware predictor with an adapted body-level
path statistic from~\citet{chen2024principled}.

\subsection{Common Experimental Protocol}
\label{subsec:common-protocol}
\begin{figure*}[t]
    \centering
    \captionsetup{justification=raggedright,singlelinecheck=false}
    \setlength{\abovecaptionskip}{3pt}
    \setlength{\belowcaptionskip}{0pt}
    \begin{minipage}[t]{0.3232323\linewidth}
        \centering
        \includegraphics[width=\linewidth,trim=2bp 5bp 1.5bp 0bp,clip]{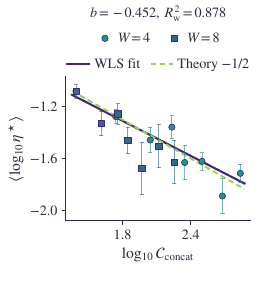}
        \caption{CIFAR-10 concat. Means $\pm$ SEM; WLS and $-1/2$ reference.}
        \label{fig:1}
    \end{minipage}\hfill
    \begin{minipage}[t]{0.3232323\linewidth}
        \centering
        \includegraphics[width=\linewidth,trim=2bp 5bp 1.5bp 0bp,clip]{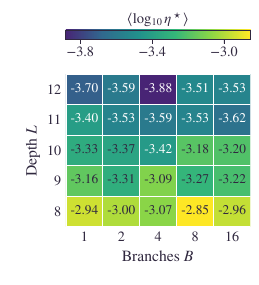}
        \caption{CIFAR-10 residual sweep. Cells show three-seed mean $\log_{10}\eta^\star$.}
        \label{fig:2_1}
    \end{minipage}\hfill
    \begin{minipage}[t]{0.3232323\linewidth}
        \centering
        \includegraphics[width=\linewidth,trim=2bp 5bp 1.5bp 0bp,clip]{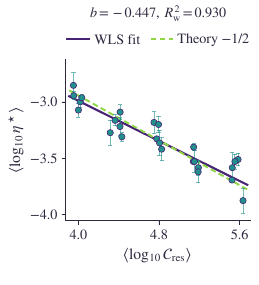}
        \caption{Residual scaling for Figure~\ref{fig:2_1} configurations. WLS and $-1/2$ reference.}
        \label{fig:2_2}
    \end{minipage}
\end{figure*}

Here $\eta^\star$ denotes the empirical learning rate selected by
training loss under the stated search procedure and training budget.
A \emph{configuration--seed search} evaluates candidate learning rates
for one architecture configuration and random seed; all search counts
below use this unit.
Scaling plots report configuration means of $\log_{10}\eta^\star$;
vertical bars indicate $\pm1$ seed standard error of the mean (SEM),
where available. Residual and hybrid-vision fits use inverse-variance
weighted least squares (WLS); CIFAR-10 concat and AG News fits use
$1/\max(\mathrm{SEM},0.02)^2$. Weighted fusion uses unweighted ordinary
least squares (OLS). We report $R_{\mathrm w}^2$ for weighted fits and
$R^2$ for unweighted fits. In Figures~\ref{fig:1}, \ref{fig:2_2},
and~\ref{fig:3_2}, solid lines show fitted relations, while dashed
references fix the slope at $-1/2$ and calibrate the intercept using
the same regression weights.
Appendix~\ref{app:experiment-protocol-details} collects the search
and coefficient-estimation details.

\subsection{Concat Families}
\label{subsec:concat-experiments}
We test the concat reduction (Proposition~\ref{prop:concat-reduction})
using networks whose blocks concatenate the most recent $W$ states and
apply a ReLU--convolution transformation with a fixed growth rate.
Thus $L$ controls depth and $W$ controls the parent-window topology.

\paragraph{Joint depth/window sweep.}
On CIFAR-10, we sweep $L\in\{12,16,19,21,24,28,32\}$ and
$W\in\{4,8\}$: 14 configurations, three seeds each, and 42 searches, with
configuration-specific 20--40-rate grids. Figure~\ref{fig:1} plots mean
$\log_{10}\eta^\star$ against $\log_{10}\mathcal C_{\mathrm{concat}}$;
the WLS slope is $-0.452$ with $R_{\mathrm w}^2=0.878$.
The shared trend across both windows supports using the concat
coefficient to describe joint changes in depth and connectivity.
At fixed $W=4$, a CINIC-10 sweep over $L\in\{10,12,\ldots,32\}$
gives slope $-0.590$ and
$R_{\mathrm w}^2=0.868$; additional CIFAR-10/CIFAR-100 sweeps appear in
Appendix~\ref{app:more-experiments}.

\paragraph{Single-anchor transfer.}
At fixed $W=4$, we take the geometric mean of the three selected
learning rates at $L=16$ as the anchor $\eta_{16}$ for each dataset.
At each other depth $L$, we predict
$\eta_{16}[\mathcal C_{\mathrm{concat}}(L)/
\mathcal C_{\mathrm{concat}}(16)]^{-1/2}$.
Relative to reusing the anchor rate, this reduces the unweighted
$\log_{10}$ learning-rate RMSE from $0.274$ to $0.092$ on CIFAR-10,
$0.209$ to $0.073$ on CIFAR-100, and $0.380$ to $0.172$ on CINIC-10.
Appendix~\ref{app:concat-transfer} compares these results with the
$L^{-3/2}$ depth rule.

\paragraph{Longer training windows.}
Additional two-, three-, and four-epoch searches on CIFAR-10 use
a common configuration set: $W=4$, $L\in\{12,16,20,24\}$, with three
seeds per configuration and 40 logarithmically spaced rates in
$[10^{-4},0.1]$.
Table~\ref{tab:training-window} summarizes the fitted slopes and weighted
$R^2$ values. The inverse-power trend persists across these training windows.

\subsection{Residual-Aware Sum Families}
\label{subsec:residual-experiments}
We test Proposition~\ref{prop:residual-aware-sum} on CIFAR-10 with a
width-128 chain of $L$ residual blocks, each combining an identity shortcut with $B$
transformed branches of bottleneck width $128/B$, aggregated with factor
$B^{-1/2}$. The coefficient $\mathcal C_{\mathrm{res}}$ uses the
initialization-time transformed-branch gains $\beta_v$ from
Sec.~\ref{subsec:residual-aware-sum}.

\paragraph{Coefficient collapse.}
We sweep $L\in\{8,9,10,11,12\}$ and $B\in\{1,2,4,8,16\}$, giving
25 configurations and 75 searches, with three seeds and a 50-rate one-epoch
search per configuration, using SGD and batch size 128.
Figure~\ref{fig:2_1} shows that both depth and branch multiplicity
affect the preferred learning rate. Figure~\ref{fig:2_2} reorganizes
the same observations by the residual-aware coefficient. Using mean
$\log_{10}\mathcal C_{\mathrm{res}}$ as the abscissa gives slope
$-0.447$ and $R_{\mathrm w}^2=0.930$, accounting for much of the
learning-rate variation across this family.
A separate two-epoch sweep uses the same depths with $B\in\{1,2,4\}$
(15 configurations and 45 searches) and a 40-rate search with local quadratic
refinement; Table~\ref{tab:training-window} reports the resulting fit.

\begin{figure*}[t]
    \centering
    \captionsetup{justification=raggedright,singlelinecheck=false}
    \setlength{\abovecaptionskip}{3pt}
    \setlength{\belowcaptionskip}{0pt}
    \begin{minipage}[t]{0.3232323\linewidth}
        \centering
        \includegraphics[width=\linewidth,trim=2bp 5bp 1.5bp 0bp,clip]{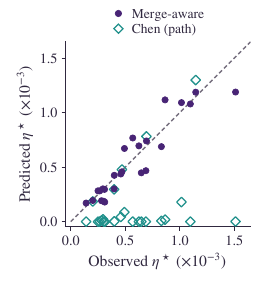}
        \caption{Adapted Chen path comparison; diagonal: $y=x$.}
        \label{fig:residual_chen}
    \end{minipage}\hfill
    \begin{minipage}[t]{0.3232323\linewidth}
        \centering
        \includegraphics[width=\linewidth,trim=2bp 5bp 1.5bp 0bp,clip]{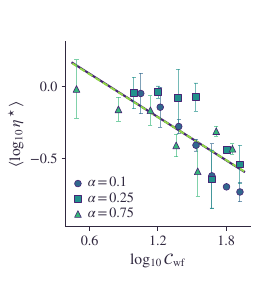}
        \caption{CIFAR-10 fusion by $\alpha$. OLS and $-1/2$ reference.}
        \label{fig:3_2}
    \end{minipage}\hfill
    \begin{minipage}[t]{0.3232323\linewidth}
        \centering
        \includegraphics[width=\linewidth,trim=2bp 5bp 1.5bp 0bp,clip]{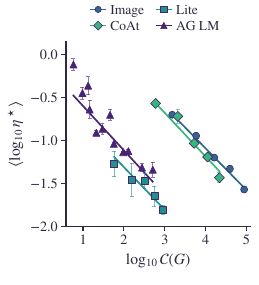}
        \caption{Hybrid and language. Means $\pm$ SEM; separate WLS.}
        \label{fig:4}
    \end{minipage}
\end{figure*}

\par\medskip
\noindent\begin{minipage}{\linewidth}
    \centering
    \captionsetup{hypcap=false,skip=4pt}
    \captionof{table}{Learning-rate scaling over longer training windows on CIFAR-10.}
    \label{tab:training-window}
    \small
    \setlength{\tabcolsep}{10pt}
    \begin{tabular}{lrrrr}
        \toprule
        Family & Epochs & Configs. & Slope $b$ & $R_{\mathrm w}^2$ \\
        \midrule
        Concat   & 2 &  4 & $-0.584$ & $0.910$ \\
                 & 3 &  4 & $-0.545$ & $0.992$ \\
                 & 4 &  4 & $-0.577$ & $0.948$ \\
        \addlinespace[2pt]
        Residual & 2 & 15 & $-0.495$ & $0.933$ \\
        \bottomrule
    \end{tabular}
\end{minipage}
\par\medskip

\paragraph{Path-statistic comparison.}
On the same 25 one-epoch configurations, we compare the residual-aware
feature $(\operatorname{mean}_{\mathrm{seed}}\mathcal C_{\mathrm{res}})^{-1/2}$
with the cubic path statistic of~\citet{chen2024principled}, adapted to
the residual body as
$\mathcal C_{\mathrm{path}}=\sum_{p\in\mathcal P_{\mathrm{body}}}\ell_p^3$,
where $\ell_p$ counts the ReLU operations along a body entrance-to-exit path.
Each predictor fixes the exponent at $-1/2$ and fits one multiplicative
constant to the arithmetic seed mean of $\eta^\star$ in the original
learning-rate scale, with equal weight for each configuration.
Figure~\ref{fig:residual_chen} gives $R^2=0.855$ for the
residual-aware predictor and $R^2=-1.906$ for the adapted path predictor;
the gray diagonal denotes exact prediction.
This comparison highlights the predictive value of retaining branch gains
and residual merge semantics in this family.

\begin{samepage}
\subsection{Weighted Fusion Families}
\label{subsec:weighted-fusion-experiments}
We study a CIFAR-10 fusion network with $T$ stages and $S=4$ streams per
stage. Each two-parent node uses the same $\alpha$, with amplitudes
$\sqrt{\alpha}$ for the preceding-stage lateral input and
$\sqrt{1-\alpha}$ for the coarser-stream input from the current stage.
Each branch uses fixed orthogonal alignment and ReLU followed by a
He-initialized projection. SGD updates only the fusion projections;
the backbone and classifier remain frozen.
\par
\end{samepage}

We sweep $T\in\{2,\ldots,8\}$ and $\alpha\in\{0.10,0.25,0.75\}$,
giving 21 configurations and 60 searches across random seeds.
At fixed $T$, $\alpha$ controls the balance between the two incoming
branches.
The search screens 25 rates for 40 minibatches per candidate, then
evaluates local candidates for one complete epoch, with refinement
where valid. Figure~\ref{fig:3_2} relates the source-to-output fusion
coefficient to the configuration mean log learning rates.
The OLS fit gives a slope of $-0.504$ and $R^2=0.617$.
The fitted exponent is close to $-1/2$ under joint variation of the
stage count and fusion weights.

\subsection{Hybrid Architectures and Language Modeling}
\label{subsec:hybrid-experiments}
We evaluate three lightweight vision variants on CIFAR-10.
Image Conformer adapts the Conformer block of~\citet{gulati2020conformer}
to image inputs, using sequential feed-forward, relative-attention,
convolutional, and feed-forward residual subblocks.
Conformer-Lite combines parallel convolutional and spatial-attention
outputs with a factor of $1/\sqrt2$ inside an $L^{-1/2}$-scaled
residual block.
CoAtNet-style is inspired by~\citet{dai2021coatnet} and repeats a
fixed-width, fixed-resolution template of MBConv, relative-attention,
and channel-feed-forward residual subblocks.
These controlled vision variants omit normalization layers.

Each vision family uses $L\in\{4,6,8,10,12\}$ and three seeds, giving
five configurations and 15 searches per family.
Here $L$ counts macro blocks for Image Conformer and CoAtNet-style,
whose internal coefficient chains contain $4L$ and $3L$ residual
subblocks, respectively; for Conformer-Lite, it counts outer residual
blocks. The $L^{-1/2}$ residual scale is included in Conformer-Lite's
architecture-graph branch coefficients.
Image Conformer and
CoAtNet-style use coefficients measured along their internal
residual-subblock chains; Conformer-Lite uses its architecture-graph
coefficient. Vision abscissae are
$\log_{10}(\operatorname{mean}_{s}\mathcal C)$.
Image Conformer and CoAtNet-style evaluate 80 candidate rates with one
complete epoch per candidate; Conformer-Lite evaluates 25 rates with
eight minibatches per candidate. All three use SGD, with local
quadratic refinement where valid.

For language modeling, we use a causal concat-convolutional model for
next-byte prediction on AG News. After byte-token and positional
embeddings, each block concatenates selected preceding states and
applies ReLU followed by a causal one-dimensional convolution.
We sweep $L\in\{8,12,16,20\}$ and $W\in\{2,4,8\}$, giving
12 configurations and 36 searches across three seeds. Each candidate rate
trains for 500 SGD steps and is selected by the mean training loss over
the final 50 steps. The predictor is $\mathcal C_{\mathrm{concat}}$.

For Image Conformer and CoAtNet-style, each subblock gain estimates
the normalized squared Frobenius norm of the Jacobian of the complete
residual map at initialization. The gains enter the downstream path
products and retain the interaction between the identity shortcut and
the transformed branch. Appendix~\ref{app:experiment-protocol-details}
describes the probe estimator and seed aggregation.

Figure~\ref{fig:4} summarizes all 27 configurations and 81 searches, with a
separate WLS fit and intercept for each family. The legend labels Image,
Lite, CoAt, and AG LM denote the four families above. In the same order, the fitted
$(b,R_{\mathrm w}^2)$ values are $(-0.486,0.996)$,
$(-0.497,0.915)$, $(-0.508,0.990)$, and $(-0.517,0.792)$.
The fitted exponents remain close to $-1/2$ across these heterogeneous
architectures and tasks, supporting the use of graph coefficients
beyond the controlled merge families.

\section{Conclusion}
\label{sec:conclusion}

We developed a unified merge calculus for learning-rate scaling on neural
computation graphs. The coefficient $\mathcal C(G)$ combines global path
structure with normalized parent influences and local propagation gains,
providing a common description of uniform sum, residual-aware sum,
concatenation, and weighted fusion. Under the stated initialization,
closure, and update-budget assumptions, the target first-step learning-rate
scale satisfies $\eta^\star(G)=\Theta(\mathcal C(G)^{-1/2})$.

Experiments on controlled concat, residual, and weighted-fusion families,
together with three hybrid vision models and causal byte-level language
modeling on AG News, support the predicted inverse-square-root trend.
Coefficients retaining internal hybrid structure yield fitted exponents
near $-1/2$, and the trend persists in two-epoch residual and two- to
four-epoch concat experiments. A same-data residual comparison highlights
the predictive value of branch gains relative to an adapted path-statistic
baseline. Single-anchor concat experiments further demonstrate
learning-rate transfer across depth within the evaluated family. Together,
these results support using merge semantics and branch strength, alongside
path structure, to predict early-training learning-rate scales.

\section{Limitations and Future Work}
\label{sec:limitations}

The analysis concerns initialization-time gradient updates, while the
experiments select learning rates using short-horizon training loss. The
strong empirical agreement observed across multiple early-training windows
suggests that the graph-aware scaling relation remains informative beyond
the first update and may extend to longer training horizons. Establishing a
rigorous connection to full-training learning-rate selection, final
validation or test performance, and long-term optimization dynamics remains
an important direction for future work. Empirical evaluation can also be
extended to larger and more diverse architectures and tasks. In residual and
some hybrid settings, the coefficient requires initialization-time
Jacobian-gain measurements rather than static topology alone.

Our LayerNorm and BatchNorm extensions provide a conditional theoretical
treatment of normalization. Scalar corrections rely on appropriate
second-moment closures, while post-merge normalization and minibatch
coupling may require matrix-valued overlap statistics. Extending these
results to more general normalization settings and training-time dynamics
remains an open direction. Likewise, incorporating momentum, Adam or AdamW,
warmup, and learning-rate schedules requires understanding
optimizer-dependent update geometry beyond the current first-step framework.

Future work will focus on tracking time-evolving branch gains and
cross-parent correlations, developing optimizer-aware graph coefficients,
and evaluating reference-calibrated learning-rate transfer over complete
training runs on larger architectures and tasks. These developments could
connect the present initialization-time calculus to practical training
dynamics and broaden the applicability of graph-aware hyperparameter
transfer.

\begin{ack}
This work received no third-party funding or in-kind support.
The authors declare no competing interests related to this work.
\end{ack}

\bibliographystyle{plainnat}
\bibliography{references}

\clearpage
\appendix
\onecolumn

\section*{Notation}
\addcontentsline{toc}{section}{Notation}
\vspace{-11pt}

\footnotesize
\setlength{\LTleft}{0pt}
\setlength{\LTright}{0pt}
\setlength{\tabcolsep}{5pt}

\begin{longtable}{L{0.20\linewidth}L{0.76\linewidth}}
\caption{Notation summary.}
\label{tab:notation}\\
\toprule
Symbol & Meaning \\
\midrule
\endfirsthead

\toprule
Symbol & Meaning \\
\midrule
\endhead

\midrule
\multicolumn{2}{r}{Continued on next page} \\
\midrule
\endfoot

\bottomrule
\endlastfoot

\multicolumn{2}{l}{\textbf{Graph and paths}}\\
$G=(V,E)$ & Neural computation graph. \\
$V_{\mathrm{tr}}$ & Set of trainable nodes in the graph. \\
$0$ & Source/input node. \\
$\out$ & Output node. \\
$\Pa(v)$ & Parent set of node $v$. \\
$p:\ell\rightsquigarrow \out$ & Directed path from source node $\ell$ to the output. \\
$L_p$ & Number of trainable nodes on path $p$. \\
$\lambda_{u\mid v}$ & Normalized second-moment contribution of parent $u$ at node $v$. \\
$\mathcal C(G)$ & Master merge-aware graph coefficient controlling the target learning-rate scale. \\
$G_s$ & A graph family indexed by a scaling variable $s$. \\
$s$ & Scaling variable used in asymptotic statements. \\

\addlinespace
\multicolumn{2}{l}{\textbf{Learning-rate target and one-step quantities}}\\
$x$ & Input example. \\
$B$ & Mini-batch (or its size, when used as a scalar). \\
$\eta$ & Learning rate. \\
$\eta^\star$ & Target learning-rate scale. \\
$\Delta^B z_i^{(v)}(x;\eta)$ & One-step update of coordinate $i$ of node representation $z^{(v)}(x)$. \\
$S_\ell(\eta;G)$ & Node-level one-step update budget at source node $\ell$. \\
$\bar S(\eta;G)$ & Network-level average one-step budget. \\

\addlinespace
\multicolumn{2}{l}{\textbf{Node representations}}\\
$z^{(v)}(x)$ & Representation at node $v$ for input $x$. \\
$M_v$ & Feature dimension of $z^{(v)}$. \\
$\sigma(\cdot)$ & Pointwise activation function. \\
$q$ & Gating factor, typically $q:=\mathbb E[\sigma'(Z)^2]$ for $Z\sim\mathcal N(0,1)$. \\

\addlinespace
\multicolumn{2}{l}{\textbf{Uniform sum on feedforward DAGs}}\\
$\din(v)$ & In-degree of node $v$, i.e., $|\Pa(v)|$. \\
$\mathcal J_v(\mu_1,\mu_2)$ & Local Jacobian-overlap quantity at node $v$ for perturbation sources $\mu_1,\mu_2$. \\
$\mathcal C_{\mathrm{sum}}(G)$ & Graph coefficient for uniform-sum DAGs. \\

\addlinespace
\multicolumn{2}{l}{\textbf{Residual-aware sum}}\\
$L=L(s)$ & Number of outer residual blocks in a residual family indexed by $s$. \\
$S_v(\cdot)$ & Transformed branch in residual block $v$, so that $z^{(v)}=z^{(v-1)}+S_v(z^{(v-1)})$. \\
$J_v(z)$ & Jacobian of the transformed branch, $J_v(z):=DS_v(z)$. \\
$\beta_v$ & Blockwise transformed-branch gain at residual block $v$. \\
$\mathcal C_{\mathrm{res}}(G)$ & Corrected residual graph coefficient. \\

\addlinespace
\multicolumn{2}{l}{\textbf{Concat reduction}}\\
$\tilde z_{u\to v}(x)$ & Aligned representation contributed by parent $u$ to concat node $v$. \\
$\tilde z^{(v)}(x)$ & Concatenated intermediate tensor at node $v$ before trainable mixing. \\
$c_{u\to v}$ & Post-alignment channel count contributed by parent $u$ to node $v$. \\
$n_v$ & Common non-channel shape index at concat node $v$. \\
$\widetilde M_{u\to v}$ & Effective aligned width on edge $u\to v$, equal to $c_{u\to v}n_v$. \\
$\widetilde M_v$ & Total concatenated width at node $v$, equal to $\sum_{r\in \Pa(v)}\widetilde M_{r\to v}$. \\
$\mathcal C_{\mathrm{concat}}(G)$ & Graph coefficient for concat-induced weighted DAGs. \\

\addlinespace
\multicolumn{2}{l}{\textbf{Weighted fusion}}\\
$a_{u,v}$ & Branch coefficient on edge $u\to v$. \\
$A_{u,v}$ & Fixed linear alignment operator on edge $u\to v$. \\
$P_{u,v}$ & Trainable projection on edge $u\to v$. \\
$\widetilde M_{u,v}$ & Intermediate aligned feature dimension on edge $u\to v$. \\
$\rho_{u,v}$ & Alignment factor, $\rho_{u,v}:=\frac{1}{M_u}\tr(A_{u,v}^\top A_{u,v})$. \\
$\Gamma_v$ & Architecture-only nodewise gain at weighted-fusion node $v$. \\
$p^\circ$ & Set of trainable receiving nodes strictly after the source node along a path $p$. \\
$\mathcal C_{\mathrm{wf}}(G)$ & First-order weighted-fusion graph coefficient. \\

\addlinespace
\multicolumn{2}{l}{\textbf{Asymptotic notation}}\\
$O(\cdot)$ & Big-O notation. \\
$\Theta(\cdot)$ & Big-Theta notation. \\
$\propto$ & Asymptotic proportionality: $f\propto g$ means $f(s)/g(s)\to \kappa\in(0,\infty)$ as $s\to\infty$. \\

\end{longtable}

\section{Derivation and Conditional Proof of Proposition~\ref{prop:uniform-sum-dag}: Uniform-Sum DAGs}
\label{app:proof-uniform-sum}

These appendices separate two different statements. Local second-moment
closures determine overlap-propagation weights and their path products.
The learning-rate laws additionally require the uniform cubic
\emph{update-budget} reduction stated in
Proposition~\ref{prop:master-formula}. We derive the former and prove the
latter conclusions conditional on that additional reduction. In
particular, a path expansion of Jacobian overlaps is not itself a
path decomposition of the squared SGD update.

\subsection{Common conventions and the first-step update}
\label{app:common-update-conventions}

Let $G_s=(V_s,E_s)$ be a finite DAG, $V_{\mathrm{tr}}$ its trainable
nodes, and $\mathrm{out}\notin V_{\mathrm{tr}}$ its terminal boundary.
All limits refer to the stated family, including its width/depth regime.
Constants in uniform estimates do not depend on the scaling variable,
source node, or path. The trainable-node set and the parameterization
must match the optimizer. An updated readout is represented as a
trainable block before the boundary; a fixed readout can still have a
nonunit or scale-dependent Jacobian gain.

Fixed operators do not contribute to $L_p$, but their propagation
factors must be retained explicitly or within adjacent branch maps.
In the main-text specializations, fixed alignments are included in
branch maps. A unit terminal gain is valid for an identity boundary,
or after explicitly accounting for a family-independent factor;
otherwise its actual propagation factors must be included.
Empty products equal one. Scalar propagation
coefficients are fixed under the averaging in their closure equations;
if gains are conditional on an initialization, the closure and bounds
must hold under that conditioning. Averaging a product of a random gain
and an overlap does not in general factor into their separate averages.

For perturbation directions $\mu_1,\mu_2$ originating upstream of node $v$,
we use the normalized Jacobian overlap
\[
\mathcal J_v(\mu_1,\mu_2)
:=\frac{1}{M_v}\mathbb E
\left\langle\partial_{\mu_1}z^{(v)},
\partial_{\mu_2}z^{(v)}\right\rangle.
\]
The local weights and gains are second-moment coefficients, not
necessarily the amplitudes used in the forward merge.

\paragraph{The full parameter update.}
Write $g_B:=\nabla_\theta\mathcal L_B(\theta)$ for the gradient with respect
to the parameters actually updated, and fix the coordinate $i_\ell$
used in the budget at each trainable node $\ell$. The linearized change is
\begin{equation}
\delta z_{i_\ell}^{(\ell)}(x;\eta)
=-\eta\,D_\theta z_{i_\ell}^{(\ell)}(x)\,g_B.
\label{eq:ad-linearized-update}
\end{equation}
This is the derivative of the representation along the SGD direction,
not an assertion that a finite parameter step is exactly linear.
Define
\begin{equation}
\mathcal U(G_s)
:=\frac{1}{|V_{\mathrm{tr}}|}
\sum_{\ell\in V_{\mathrm{tr}}}
\mathbb E\!\left[
\left(D_\theta z_{i_\ell}^{(\ell)}(x)g_B\right)^2
\right].
\label{eq:ad-exact-update-coefficient}
\end{equation}
The expectation uses the same data, minibatch, and initialization
conventions as the update budget. Without any path-independence
assumption, the linearized budget is exactly
$\bar S_{\mathrm{lin}}(\eta;G_s)=\eta^2\mathcal U(G_s)$.
In coordinates, the summand involves
\[
\sum_{\mu,\nu}
\mathbb E\!\left[
(\partial_\mu z_{i_\ell}^{(\ell)})
(\partial_\nu z_{i_\ell}^{(\ell)})
(g_B)_\mu(g_B)_\nu
\right].
\]
Thus the relevant statistic includes the gradient and its correlations
with the parameter Jacobian. Unconditional two-direction overlaps alone
do not determine it. A mean-coordinate budget can be treated by averaging
these identities over $i_\ell$; identification with one representative
coordinate requires the corresponding symmetry.

For an actual finite update, put
$R_{\ell,i_\ell}:=\Delta z_{i_\ell}^{(\ell)}-
\delta z_{i_\ell}^{(\ell)}$ and
$\bar R_2:=|V_{\mathrm{tr}}|^{-1}
\sum_\ell\mathbb E[R_{\ell,i_\ell}^2]$.
Cauchy--Schwarz gives
\begin{equation}
\left|\bar S-\eta^2\mathcal U(G_s)\right|
\leq 2\sqrt{\eta^2\mathcal U(G_s)\bar R_2}+\bar R_2.
\label{eq:ad-linearization-error}
\end{equation}
Consequently, interpreting the linearized scale as a finite-step scale
requires suitable remainder control at that scale, for example
$\bar R_2=o(\eta^2\mathcal U(G_s))$. No such control follows merely
from fan-in initialization.

\paragraph{Propagation versus direct parameter injection.}
For a block map $z^{(v)}=F_v((z^{(u)})_{u\in\mathrm{Pa}(v)};\theta_v)$,
the chain rule for a parameter perturbation contains both terms
\[
\delta z^{(v)}
=\sum_{u\in\mathrm{Pa}(v)}D_uF_v\,\delta z^{(u)}
 +D_{\theta_v}F_v\,\delta\theta_v.
\]
The local propagation lemmas below concern the first term, with no new
injection at the receiving node. A source-localized tangent is obtained
by injecting a direction at one representation $z^{(\ell)}$ and
propagating it to descendants, with all other direct injections zero.
It must not be identified with a perturbation of every upstream
parameter. Source terms and their correlations in the full SGD update
are part of the separate update-budget reduction.

\subsection{Local overlap recursion for uniform sum}

For the homogeneous-width uniform-sum model, hidden nodes have width
$n$ and
\[
z^{(v)}=\sum_{u\in\mathrm{Pa}(v)}
W^{(u,v)}\sigma(z^{(u)}),
\qquad
W^{(u,v)}_{ij}\sim
\mathcal N\!\left(0,\frac{1}{q\,d_{\mathrm{in}}(v)n}\right).
\]
Here incoming matrices are independent and centered, and $q>0$ is the
activation-gating normalization ($q=1/2$ for ReLU). For upstream tangents
$g_u^a$, $a\in\{1,2\}$, put
\[
D_u:=\operatorname{diag}(\sigma'(z^{(u)})),
\qquad
\mathcal J_u^{ab}:=\frac1n\mathbb E\langle g_u^a,g_u^b\rangle.
\]
The tangents and parent activations must be independent of the fresh
incoming matrices at the receiving node. In particular, this averaging
argument does not apply directly to loss-dependent update directions
that already depend on those same matrices.

\begin{assumption}[Activation--tangent closure]
\label{ass:uniform-gate-closure}
For the tangent pairs under consideration, including their diagonal
pairs, suppose
\begin{equation}
\frac1n\mathbb E\langle D_u g_u^a,D_u g_u^b\rangle
=q\mathcal J_u^{ab}+r_{u,v}^{ab},
\qquad
|r_{u,v}^{ab}|
\leq q\delta_s\sqrt{\mathcal J_u^{aa}\mathcal J_u^{bb}},
\label{eq:uniform-gate-closure}
\end{equation}
where $\delta_s\geq0$ is uniform over the relevant nodes and tangents.
\end{assumption}

This is a joint moment condition. The identity
$\mathbb E[D_u^2]=qI$ alone does not imply it, since $D_u$ and $g_u^a$
can be correlated. A valid symmetry or conditional-moment argument for
the chosen tangent class can establish the condition; otherwise it is
an explicit closure assumption.

\begin{lemma}[Uniform-sum overlap recursion]
\label{lem:dag-jacobian-conservation}
Under the stated fresh-matrix initialization and
Assumption~\ref{ass:uniform-gate-closure},
\begin{equation}
\mathcal J_v^{ab}
=\frac{1}{d_{\mathrm{in}}(v)}
\sum_{u\in\mathrm{Pa}(v)}\mathcal J_u^{ab}+e_v^{ab},
\qquad
e_v^{ab}=\frac{1}{q\,d_{\mathrm{in}}(v)}
\sum_{u\in\mathrm{Pa}(v)}r_{u,v}^{ab}.
\label{eq:uniform-local-corrected}
\end{equation}
In particular,
\[
|e_v^{ab}|\leq\delta_s
\sum_{u\in\mathrm{Pa}(v)}
\frac{\sqrt{\mathcal J_u^{aa}\mathcal J_u^{bb}}}
{d_{\mathrm{in}}(v)}.
\]
Exact conservation holds if the gating remainders vanish.
\end{lemma}

\begin{proof}
Let $\mathcal F_v^-$ contain the parent activations and tangents but not
the fresh incoming matrices at $v$. The chain rule gives
$g_v^a=\sum_uW^{(u,v)}D_ug_u^a$.
Conditional on $\mathcal F_v^-$, independence and centering eliminate
cross-parent matrix terms. Moreover,
$\mathbb E[(W^{(u,v)})^\top W^{(u,v)}\mid\mathcal F_v^-]
=(q\,d_{\mathrm{in}}(v))^{-1}I$.
Therefore the correct conditional identity is
\[
\mathbb E\!\left[\frac1n\langle g_v^a,g_v^b\rangle
\,\middle|\,\mathcal F_v^-\right]
=\frac{1}{q\,d_{\mathrm{in}}(v)n}
\sum_u\langle D_ug_u^a,D_ug_u^b\rangle.
\]
Take total expectation, then apply
\eqref{eq:uniform-gate-closure}. This gives the recursion and its error
bound without replacing a fixed gate by its unconditional average
inside the conditional expectation.
\end{proof}

The output boundary obeys this uniform recursion only if it has the
same normalized closure, or is a single-parent identity boundary.
An unspecified output initialization cannot be covered by the
hidden-layer initialization statement alone.

\subsection{A shared path expansion and explicit error control}
\label{app:general-path-expansion}

For nonnegative scalar edge coefficients
$k_{u,v}:=\gamma_v\lambda_{u\mid v}$, define the propagation kernel
\begin{equation}
T(a,b):=\sum_{p:a\rightsquigarrow b}\prod_{(u,v)\in p}k_{u,v},
\qquad T(a,a):=1.
\label{eq:ad-propagation-kernel}
\end{equation}
Set $T(a,b)=0$ when $a$ cannot reach $b$.
For a single source $\ell$, let $\mathcal D_\ell$ consist of $\ell$ and
its descendants. Suppose the overlap recurrence holds at every other
node of this subgraph, with zero tangents outside it, and let
$Q^{ab}:=\mathcal J_\ell^{ab}$.

\begin{lemma}[Path expansion with the propagated remainder]
\label{lem:dag-path-expansion}
If
$\mathcal J_v^{ab}=\sum_{u\in\mathrm{Pa}(v)}k_{u,v}\mathcal J_u^{ab}
+e_v^{ab}$ for $v\in\mathcal D_\ell\setminus\{\ell\}$, then
\begin{align}
\mathcal J_t^{ab}
&=T(\ell,t)Q^{ab}+R_{\ell,t}^{ab},
\label{eq:ad-green-expansion}\\
R_{\ell,t}^{ab}
&=\sum_{w\in\mathcal D_\ell\setminus\{\ell\}}
T(w,t)e_w^{ab}.
\label{eq:ad-green-remainder}
\end{align}
Here $a,b\in\{1,2\}$ index the tangent pair, while $t$ is the target
node; terms with $T(w,t)=0$ vanish.
\end{lemma}

\begin{proof}
At $t=\ell$ the identity is the source condition. Substitute the
claimed formulas for all parents in a topological ordering. Appending
the last edge to a path produces each source-to-$t$ path once, and
propagates every earlier error by the same path products. The new
local error is the $w=t$ term because $T(t,t)=1$. This proves both
identities by induction. Finiteness and acyclicity ensure that all sums
are finite.
\end{proof}

For a fixed pair and $E_\ell:=\sqrt{Q^{11}Q^{22}}$, a sufficient
relative-error condition at the output is
\begin{equation}
\sum_{w\in\mathcal D_\ell\setminus\{\ell\}}
T(w,\mathrm{out})|e_w^{12}|
=o\!\left(T(\ell,\mathrm{out})E_\ell\right),
\label{eq:ad-propagated-relative-error}
\end{equation}
for sources with nonzero comparison scale. If the scale is zero, the
corresponding zero-error conclusion must be checked separately.
Unlike a bound on the maximum parent energy, this condition measures
errors after their actual downstream propagation.

\begin{lemma}[A sufficient weighted local error condition]
\label{lem:ad-relative-propagation}
Suppose, for all $a,b\in\{1,2\}$ and receiving nodes,
\begin{equation}
|e_v^{ab}|\leq\delta_s\sum_{u\in\mathrm{Pa}(v)}
k_{u,v}\sqrt{\mathcal J_u^{aa}\mathcal J_u^{bb}}.
\label{eq:ad-weighted-local-error}
\end{equation}
Let $H_s$ bound the number of edges in any source-to-output path,
including fixed receiving operators if they are represented explicitly.
Then, at the output target,
\begin{equation}
|R_{\ell,\mathrm{out}}^{12}|
\leq\delta_s H_s(1+\delta_s)^{H_s}
T(\ell,\mathrm{out})\sqrt{Q^{11}Q^{22}}.
\label{eq:ad-relative-propagation-bound}
\end{equation}
Thus $H_s\delta_s\to0$ implies the relative remainder estimate at the output.
\end{lemma}

\begin{proof}
For the proof, consider nodes $v$ lying on a directed path
$\ell\rightsquigarrow\mathrm{out}$. Let $d_v$ be the maximum number
of edges from $\ell$ to $v$; then $d_v\leq H_s$.
Descendants of $\ell$ outside this set have $T(v,\mathrm{out})=0$
and do not contribute to the output remainder.
The diagonal recurrence and \eqref{eq:ad-weighted-local-error} give,
by induction,
\[
\mathcal J_v^{aa}\leq
(1+\delta_s)^{d_v}T(\ell,v)Q^{aa}.
\]
Consequently,
\[
|e_v^{12}|\leq
\delta_s(1+\delta_s)^{H_s}T(\ell,v)
\sqrt{Q^{11}Q^{22}}.
\]
A combinatorial identity for nonnegative path weights is
\[
\sum_{w\in\mathcal D_\ell\setminus\{\ell\}}
T(\ell,w)T(w,\mathrm{out})
=\sum_{p:\ell\rightsquigarrow\mathrm{out}}|E(p)|
\prod_{(u,v)\in p}k_{u,v}
\leq H_sT(\ell,\mathrm{out}).
\]
Indeed, splitting a path at each receiving node counts it once per
edge. Substitution into \eqref{eq:ad-green-remainder} proves the bound.
The same induction handles zero source diagonal energy. Finally,
$(1+\delta_s)^{H_s}\leq\exp(H_s\delta_s)$.
\end{proof}

For uniform sum, Lemma~\ref{lem:dag-jacobian-conservation} supplies
\eqref{eq:ad-weighted-local-error} with
$k_{u,v}=1/d_{\mathrm{in}}(v)$. These results concern propagation of a
single injected tangent pair. They do not remove the direct source
terms or the gradient correlations in
\eqref{eq:ad-linearized-update}.

\subsection{Conditional update-budget comparison}
\label{app:conditional-cubic-reduction}

The sequential calculations of~\citet{jelassi2023depth} and the
architecture-specific depth laws of~\citet{wu2026hyperparameter}
motivate a cubic scale in their respective settings. Their depth and
initialization conventions must be retained when applying them.
In particular, a sequential result for the update at layer $\ell$
does not identify that update with a cubic function of the
\emph{downstream} length $L-\ell+1$. Nor does selecting a path in a DAG
remove the other branches that affect its activations and gradients.
We therefore use the cubic update reduction as the independent
condition in Proposition~\ref{prop:master-formula}, rather than citing
it as a proved lemma for arbitrary source--path pairs.

\begin{lemma}[Conditional path-budget comparison]
\label{lem:sequential-path}
\label{lem:conditional-path-budget}
Suppose the \emph{network-level} first-step budget admits
\begin{equation}
\bar S(\eta;G_s)=\frac{1}{|V_{\mathrm{tr}}|}
\sum_{\ell\in V_{\mathrm{tr}}}\sum_{p:\ell\rightsquigarrow\mathrm{out}}
\omega(p)q_{\ell,p}(\eta)+r_s(\eta),
\label{eq:ad-cubic-reduction}
\end{equation}
where $\omega(p)=\prod_{(u,v)\in p}k_{u,v}\geq0$,
$L_p=|p\cap V_{\mathrm{tr}}|$, and
\[
c_-\eta^2L_p^3\leq q_{\ell,p}(\eta)\leq c_+\eta^2L_p^3,
\qquad 0<c_-\leq c_+<\infty,
\]
with constants independent of $s$, $\ell$, and $p$, and
$r_s=o(\eta^2\mathcal C(G_s))$ uniformly in the target learning-rate
regime. Here $q_{\ell,p}$ is the leading update contribution after
separating its downstream factor $\omega(p)$; $r_s$ includes the
accumulated closure, path-reduction, and linearization errors.
Then
\[
\bar S(\eta;G_s)=\Theta\!\left(\eta^2\mathcal C(G_s)\right),
\qquad
\eta^\star(G_s)=\Theta\!\left(\mathcal C(G_s)^{-1/2}\right)
\]
under the criterion $\bar S(\eta^\star;G_s)=\Theta(1)$.
\end{lemma}

\begin{proof}
Nonnegative path weights give
\[
c_-\eta^2\mathcal C(G_s)
\leq\bar S(\eta;G_s)-r_s(\eta)
\leq c_+\eta^2\mathcal C(G_s).
\]
For sufficiently large $s$, absorb the remainder into the bounds; for
example the lower constant can be reduced to $c_-/2$. If
$0<\tau_-\leq\bar S(\eta^\star;G_s)\leq\tau_+<\infty$, the resulting
two-sided inequalities imply
$\eta^{\star 2}\mathcal C(G_s)=\Theta(1)$. Taking square roots proves
the claim.
\end{proof}

Equation~\eqref{eq:ad-cubic-reduction} is an assumption about the actual
update budget, not a definition of that budget or a consequence of
Lemma~\ref{lem:dag-path-expansion}. In particular, $q_{\ell,p}$ need
not equal a nodewise update $S_\ell$. Verifying the reduction for a
specific architecture requires control of the source terms, joint
moments, loss/readout normalization, and all accumulated remainders.
A finite-width error $O(n^{-1})$ at fixed depth cannot be discarded
in a growing-depth family without such uniform control.

\paragraph{Scaling notation and reference calibration.}
We use $f=\Theta(g)$ when $f/g$ is bounded above and below by positive
constants independent of $s$, and reserve $f\propto g$ for the stronger
relation $f(s)/g(s)\to\kappa\in(0,\infty)$.
The general learning-rate laws in Sec.~\ref{sec:merge-calculus}
are stated at the $\Theta$ level.
A proportional refinement follows if the normalized network-level
budget $\bar S(\eta;G_s)/(\eta^2\mathcal C(G_s))$ converges to a
positive constant uniformly at the target scale and a common fixed
update budget is used. This additional refinement is not assumed
for the general results.

For practical transfer, the order-level law motivates the calibrated
predictor
\begin{equation}
\widehat\eta(G;G_0)
:=
\eta_0
\left(
\frac{\mathcal C(G)}{\mathcal C(G_0)}
\right)^{-1/2},
\label{eq:graph-transfer-predictor}
\end{equation}
where $\eta_0$ is calibrated on a reference graph $G_0$ within the
same family and training protocol. Its accuracy is evaluated
empirically; a vanishing relative prediction error does not follow
from the $\Theta$ relation alone.

\paragraph{Conditional conclusion for uniform sum.}
The local factors are $\gamma_v=1$ and
$\lambda_{u\mid v}=1/d_{\mathrm{in}}(v)$, hence
\[
\mathcal C_{\mathrm{sum}}(G_s)
=\frac{1}{|V_{\mathrm{tr}}|}
\sum_{\ell\in V_{\mathrm{tr}}}\sum_{p:\ell\rightsquigarrow\mathrm{out}}
\left(\prod_{v\in p\setminus\{\ell\}}
\frac{1}{d_{\mathrm{in}}(v)}\right)L_p^3.
\]
Under the additional update reduction in
Proposition~\ref{prop:master-formula},
Lemma~\ref{lem:conditional-path-budget} proves
$\eta^\star=\Theta(\mathcal C_{\mathrm{sum}}^{-1/2})$.
This proves Proposition~\ref{prop:uniform-sum-dag} under its explicit
closure and update-reduction assumptions, not from uniform fan-in
initialization alone.

\section{Derivation and Conditional Proof of Proposition~\ref{prop:residual-aware-sum}: Residual-Aware Chains}
\label{app:proof-residual-sum}

\paragraph{Setup.}
Consider $L=L(s)$ residual blocks
\[
z^{(v)}=z^{(v-1)}+S_v(z^{(v-1)}),
\qquad v=1,\ldots,L,
\]
with equal input/output dimensions $M_v=M_{v-1}$ for the identity
shortcut. Write $J_v:=DS_v(z^{(v-1)})$ for the transformed-branch
Jacobian, including any branch or depth scaling. Its scalar gain is
\[
\beta_v=\frac{1}{M_v}
\mathbb E_{x,\xi}\|J_v^\top\xi\|_2^2,
\qquad \xi\sim\mathcal N(0,I_{M_v}).
\]
The averaging convention for $\beta_v$ must agree with that used in the
closure, as specified in Appendix~\ref{app:common-update-conventions}.
The trace formula measures average Jacobian energy; it does not by
itself establish isotropy on the particular tangent directions.

For tangents with no direct injection at receiving block $v$, set
$g_a^{(v-1)}:=\partial_{\mu_a}z^{(v-1)}$ and
\[
\mathcal J_{v-1}^{ab}
:=\frac{1}{M_{v-1}}\mathbb E
\langle g_a^{(v-1)},g_b^{(v-1)}\rangle.
\]
The identity and transformed routes are branches of the same graph
parent. They are not averaged with weights $1/2$.

\begin{assumption}[Residual block closure]
\label{ass:residual-closure}
For each pair $a,b\in\{1,2\}$, assume
\begin{align}
\frac1{M_v}\mathbb E\langle J_vg_a^{(v-1)},J_vg_b^{(v-1)}\rangle
&=\beta_v\mathcal J_{v-1}^{ab}+r_v^{ab},
\label{eq:residual-closure-diag}\\
\frac1{M_v}\mathbb E\langle g_a^{(v-1)},J_vg_b^{(v-1)}\rangle
&=m_v^{(1),ab},
\label{eq:residual-closure-cross1}\\
\frac1{M_v}\mathbb E\langle J_vg_a^{(v-1)},g_b^{(v-1)}\rangle
&=m_v^{(2),ab},
\label{eq:residual-closure-cross2}
\end{align}
where, uniformly over relevant blocks and pairs,
\[
|r_v^{ab}|\leq\varepsilon_s
\sqrt{\mathcal J_{v-1}^{aa}\mathcal J_{v-1}^{bb}},
\qquad
|m_v^{(1),ab}|+|m_v^{(2),ab}|
\leq\varepsilon_s\sqrt{\mathcal J_{v-1}^{aa}\mathcal J_{v-1}^{bb}}.
\]
Assume $\beta_v\geq0$ is well-defined and uniformly bounded, and
$L(s)\varepsilon_s\to0$.
\end{assumption}

These conditions concern the joint law of $J_v$ and the upstream
tangents. Centered initialization can support them for suitable block
models, but centering alone does not prove them for an arbitrary
nonlinear or hybrid branch.

\begin{lemma}[Residual block recursion]
\label{lem:residual-block-recursion}
Under Assumption~\ref{ass:residual-closure},
\[
\mathcal J_v^{ab}=(1+\beta_v)\mathcal J_{v-1}^{ab}+e_v^{ab},
\qquad
|e_v^{ab}|\leq2\varepsilon_s
\sqrt{\mathcal J_{v-1}^{aa}\mathcal J_{v-1}^{bb}}.
\]
\end{lemma}

\begin{proof}
The propagated tangent is $g_a^{(v)}=(I+J_v)g_a^{(v-1)}$.
Expanding its inner product with $g_b^{(v)}$ gives the identity term,
the transformed--transformed term, and the two mixed terms.
Normalize by $M_v=M_{v-1}$, take expectation, and apply
\eqref{eq:residual-closure-diag}--\eqref{eq:residual-closure-cross2}.
The error is
$e_v^{ab}=r_v^{ab}+m_v^{(1),ab}+m_v^{(2),ab}$, proving the bound.
\end{proof}

\begin{lemma}[Chainwise unrolling with a uniform remainder]
\label{lem:residual-chain-unrolling}
Inject a tangent pair at block $\ell$, with no later direct source.
Let
\[
P_{\ell,v}:=\prod_{j=\ell+1}^{v}(1+\beta_j),
\qquad P_{v,v}=1,
\qquad Q^{ab}:=\mathcal J_\ell^{ab}.
\]
Then
\begin{align*}
\mathcal J_v^{12}&=P_{\ell,v}Q^{12}+R_{\ell,v}^{12},\\
R_{\ell,v}^{12}&=\sum_{j=\ell+1}^{v}P_{j,v}e_j^{12},
\end{align*}
and, writing $d=v-\ell$,
\begin{equation}
|R_{\ell,v}^{12}|
\leq2\varepsilon_s d\,e^{2\varepsilon_s d}
P_{\ell,v}\sqrt{Q^{11}Q^{22}}.
\label{eq:residual-explicit-remainder}
\end{equation}
In particular, the remainder is relatively lower order uniformly over
$\ell,v$ when $L\varepsilon_s\to0$.
\end{lemma}

\begin{proof}
The displayed remainder formula follows by repeated substitution.
For each diagonal pair, Lemma~\ref{lem:residual-block-recursion} gives
\[
\mathcal J_j^{aa}\leq
(1+\beta_j+2\varepsilon_s)\mathcal J_{j-1}^{aa}.
\]
Since $1+\beta_j\geq1$, induction yields
\[
\mathcal J_j^{aa}\leq
P_{\ell,j}\exp(2\varepsilon_s(j-\ell))Q^{aa}.
\]
Hence
\[
|e_j^{12}|\leq2\varepsilon_s P_{\ell,j-1}
\exp(2\varepsilon_s(j-\ell-1))\sqrt{Q^{11}Q^{22}}.
\]
Use
$P_{j,v}P_{\ell,j-1}=P_{\ell,v}/(1+\beta_j)\leq P_{\ell,v}$
in the remainder sum. Bounding each exponential by
$e^{2\varepsilon_s d}$ proves \eqref{eq:residual-explicit-remainder}.
\end{proof}

\paragraph{Conditional graph-budget conclusion.}
The residual recursion has $\lambda_{v-1\mid v}=1$ and
$\gamma_v=1+\beta_v$. With one trainable node per block and a unit
terminal boundary, the unique path from $\ell$ has
$L_p=L-\ell+1$ and propagation weight $P_{\ell,L}$. Therefore
\[
\mathcal C_{\mathrm{res}}(G_s)
=\frac1L\sum_{\ell=1}^{L}
P_{\ell,L}(L-\ell+1)^3.
\]
The path-weight identity is a consequence of the recursion. The
statement that these weights multiply cubic \emph{update}
contributions is the independent reduction in
Proposition~\ref{prop:master-formula}. Under that condition,
Lemma~\ref{lem:conditional-path-budget} gives
\[
\bar S(\eta;G_s)=\Theta(\eta^2\mathcal C_{\mathrm{res}}(G_s)),
\qquad
\eta^\star(G_s)=\Theta(\mathcal C_{\mathrm{res}}(G_s)^{-1/2}).
\]
This proves the revised Proposition~\ref{prop:residual-aware-sum}
with its stated assumptions. It does not identify the actual update
of representation $z^{(\ell)}$ with an isolated downstream chain.
In particular, the overlap unrolling lemma alone does not prove a
nodewise identity
$S_\ell\asymp\eta^2P_{\ell,L}(L-\ell+1)^3$.

\section{Derivation and Conditional Proof of Proposition~\ref{prop:concat-reduction}: Concat Reduction}
\label{app:proof-concat}

\paragraph{Setup.}
For each $u\in\mathrm{Pa}(v)$, let the aligned representation be
$\tilde z_{u\to v}\in\mathbb R^{c_{u\to v}\times n_v}$, and put
\[
\widetilde M_{u\to v}:=c_{u\to v}n_v,
\qquad
\widetilde M_v:=\sum_{r\in\mathrm{Pa}(v)}\widetilde M_{r\to v},
\qquad
w_{u,v}:=\frac{\widetilde M_{u\to v}}{\widetilde M_v}.
\]
The node concatenates these tensors and applies a trainable map
$z^{(v)}=\Phi_v(\tilde z^{(v)};\theta_v)$.
For upstream tangent pairs with no direct injection at $v$, define
\[
\mathcal J_u^{ab}:=\frac1{M_u}\mathbb E\langle g_u^a,g_u^b\rangle,
\qquad
\widetilde{\mathcal J}_{u,v}^{ab}:=
\frac1{\widetilde M_{u\to v}}
\mathbb E\langle\tilde g_{u\to v}^a,\tilde g_{u\to v}^b\rangle,
\]
where $\tilde g_{u\to v}^a=\partial_{\mu_a}\tilde z_{u\to v}$.
Write
$\Xi_v^{ab}:=\max_{u\in\mathrm{Pa}(v)}
\sqrt{\mathcal J_u^{aa}\mathcal J_u^{bb}}$.

\begin{assumption}[Concat block closure]
\label{ass:concat-closure}
For all relevant tangent pairs, including diagonal pairs, assume the
following local relations:
\begin{align}
\widetilde{\mathcal J}_{u,v}^{ab}
&=\mathcal J_u^{ab}+a_{u,v}^{ab},
\label{eq:concat-align-pres}\\
\frac1{M_v}\mathbb E\langle
D_u\Phi_v\tilde g_{u\to v}^a,
D_u\Phi_v\tilde g_{u\to v}^b\rangle
&=w_{u,v}\widetilde{\mathcal J}_{u,v}^{ab}+r_{u,v}^{ab},
\label{eq:concat-diag}\\
\sum_{u\ne r}\frac1{M_v}\mathbb E\langle
D_u\Phi_v\tilde g_{u\to v}^a,
D_r\Phi_v\tilde g_{r\to v}^b\rangle
&=m_v^{ab}.
\label{eq:concat-cross}
\end{align}
All Jacobians are evaluated at the current initialization and aligned
activations. The uniform error bounds are
\[
|a_{u,v}^{ab}|\leq\varepsilon_s
\sqrt{\mathcal J_u^{aa}\mathcal J_u^{bb}},
\qquad
\sum_u|r_{u,v}^{ab}|\leq\varepsilon_s\Xi_v^{ab},
\qquad
|m_v^{ab}|\leq\varepsilon_s\Xi_v^{ab}.
\]
When a relative path estimate is used, additionally require the
propagated-error condition
\eqref{eq:ad-propagated-relative-error} for the resulting local errors,
or a sufficient condition such as
\eqref{eq:ad-weighted-local-error} with $H_s\delta_s\to0$.
\end{assumption}

Alignment preservation is a property to verify, not a consequence of
an operator being deterministic. For example, reshaping preserves the
Euclidean inner product, whereas arbitrary cropping or interpolation
need not preserve the normalized overlap on the relevant tangents.
Nonunit alignment effects must instead be incorporated into the local
coefficients.

\begin{lemma}[Local width-weighted recursion]
\label{lem:concat-local-recursion}
Under the local relations in Assumption~\ref{ass:concat-closure},
\[
\mathcal J_v^{ab}
=\sum_{u\in\mathrm{Pa}(v)}\lambda_{u\mid v}\mathcal J_u^{ab}
+e_v^{ab},
\qquad
\lambda_{u\mid v}=w_{u,v}
=\frac{c_{u\to v}}{\sum_r c_{r\to v}},
\]
where
\[
e_v^{ab}=\sum_u w_{u,v}a_{u,v}^{ab}
 +\sum_u r_{u,v}^{ab}+m_v^{ab},
\qquad |e_v^{ab}|\leq3\varepsilon_s\Xi_v^{ab}.
\]
Thus the scalar factors are $\gamma_v=1$ and the stated width shares.
\end{lemma}

\begin{proof}
The chain rule gives
$g_v^a=\sum_uD_u\Phi_v\tilde g_{u\to v}^a$.
Expanding the inner product with $g_v^b$ separates the diagonal
parent terms and the cross-parent sum. Apply
\eqref{eq:concat-diag} and \eqref{eq:concat-cross}, then substitute
\eqref{eq:concat-align-pres}. Since $w_{u,v}\geq0$ and
$\sum_uw_{u,v}=1$, the stated error bound follows.
Finally, the common factor $n_v$ cancels in
$\widetilde M_{u\to v}/\widetilde M_v$, yielding the channel-share
formula.
\end{proof}

\paragraph{A concrete local mixing case.}
For a fresh dense ReLU mixing map
$\Phi_v(\tilde z)=W_v\sigma(\tilde z)$ with independent centered entries
of variance $1/(q\widetilde M_v)$, condition on the aligned parent
activations and tangents. Independence and centering make cross-parent
terms vanish in this conditional average. After taking total expectation,
the diagonal term is
\[
\frac{1}{q\widetilde M_v}
\mathbb E\langle D_u\tilde g_{u\to v}^a,
D_u\tilde g_{u\to v}^b\rangle.
\]
Under the corresponding activation--tangent closure it becomes
$w_{u,v}\widetilde{\mathcal J}_{u,v}^{ab}$, up to its closure error.
This calculation establishes the local width factor for that mixing
model; it does not establish the full SGD update reduction, nor
independence for loss-dependent tangent directions.

\begin{lemma}[Concat path expansion]
\label{lem:concat-path-expansion}
On the reduced concat graph with a single-parent identity terminal,
inject a pair only at $\ell$ and let
\[
T_{\mathrm{cat}}(a,b):=
\sum_{p:a\rightsquigarrow b}\prod_{(u,v)\in p}\lambda_{u\mid v}.
\]
Then
\[
\mathcal J_{\mathrm{out}}^{12}
=T_{\mathrm{cat}}(\ell,\mathrm{out})\mathcal J_\ell^{12}
 +R_{\ell}^{12},
\qquad
R_{\ell}^{12}=\sum_{w\in\mathcal D_\ell\setminus\{\ell\}}
T_{\mathrm{cat}}(w,\mathrm{out})e_w^{12}.
\]
Under the propagated relative-error condition in
Assumption~\ref{ass:concat-closure},
\[
|R_{\ell}^{12}|=o\!\left(
T_{\mathrm{cat}}(\ell,\mathrm{out})
\sqrt{\mathcal J_\ell^{11}\mathcal J_\ell^{22}}\right)
\]
for a nonzero comparison scale.
\end{lemma}

\begin{proof}
Apply Lemma~\ref{lem:dag-path-expansion} with
$k_{u,v}=\lambda_{u\mid v}$, followed by
\eqref{eq:ad-propagated-relative-error}. Alternatively,
Lemma~\ref{lem:ad-relative-propagation} gives the displayed estimate
under its weighted local condition.
\end{proof}

The local estimate $|e_v|\leq3\varepsilon_s\Xi_v$ and a condition
$H_s\varepsilon_s\to0$ are not, by themselves, a relative-error proof:
$\Xi_v$ is a maximum over parents, while the leading term can assign
a very small weight to the parent carrying most tangent energy. The
explicit propagation condition prevents this loss of scale.

\paragraph{Conditional graph-budget conclusion.}
On this reduced graph, substituting the derived weights gives
\[
\mathcal C_{\mathrm{concat}}(G_s)
=\frac1{|V_{\mathrm{tr}}|}
\sum_{\ell\in V_{\mathrm{tr}}}\sum_{p:\ell\rightsquigarrow\mathrm{out}}
\left(\prod_{(u,v)\in p}\lambda_{u\mid v}\right)L_p^3.
\]
Under the independent uniform cubic update reduction of
Proposition~\ref{prop:master-formula},
Lemma~\ref{lem:conditional-path-budget} proves
\[
\bar S=\Theta(\eta^2\mathcal C_{\mathrm{concat}}),
\qquad
\eta^\star=\Theta(\mathcal C_{\mathrm{concat}}^{-1/2}),
\]
which is the revised Proposition~\ref{prop:concat-reduction}.
No identification of a DAG branch with an isolated sequential network
is used in this implication.

\section{Derivation and Conditional Proof of Proposition~\ref{prop:weighted-fusion}: Weighted Fusion}
\label{app:proof-weighted-fusion}

\paragraph{Setup.}
A weighted-fusion node is
\[
z^{(v)}=\sum_{u\in\mathrm{Pa}(v)}
a_{u,v}P_{u,v}A_{u,v}\sigma(z^{(u)}),
\]
with fixed branch amplitudes $a_{u,v}$, fixed linear alignments
$A_{u,v}:\mathbb R^{M_u}\to\mathbb R^{\widetilde M_{u,v}}$, and
trainable projections
$P_{u,v}:\mathbb R^{\widetilde M_{u,v}}\to\mathbb R^{M_v}$.
Set
\[
\rho_{u,v}:=\frac1{M_u}\operatorname{tr}(A_{u,v}^\top A_{u,v}),
\qquad
\widetilde g_{u\to v}^a:=A_{u,v}D_u g_u^a,
\qquad D_u=\operatorname{diag}(\sigma'(z^{(u)})).
\]
Let
$\mathcal J_u^{ab}:=M_u^{-1}\mathbb E\langle g_u^a,g_u^b\rangle$
and
$\Xi_v^{ab}:=\max_{u\in\mathrm{Pa}(v)}
\sqrt{\mathcal J_u^{aa}\mathcal J_u^{bb}}$.
The amplitude and alignment are fixed during the update. If they are
trainable, their parameter derivatives must be added to the update
analysis; the present proof does not silently include them.

\begin{assumption}[Weighted-fusion block closure]
\label{ass:wf-closure}
Assume $\Gamma_v:=\sum_u a_{u,v}^2\rho_{u,v}>0$.
For each relevant tangent pair, including diagonal pairs, assume
\begin{align}
\frac1{M_v}\mathbb E\langle
 a_{u,v}P_{u,v}\widetilde g_{u\to v}^a,
 a_{u,v}P_{u,v}\widetilde g_{u\to v}^b\rangle
&=a_{u,v}^2\rho_{u,v}\mathcal J_u^{ab}+r_{u,v}^{ab},
\label{eq:wf-diag}\\
\sum_{u\ne r}\frac1{M_v}\mathbb E\langle
 a_{u,v}P_{u,v}\widetilde g_{u\to v}^a,
 a_{r,v}P_{r,v}\widetilde g_{r\to v}^b\rangle
&=m_v^{ab},
\label{eq:wf-cross}
\end{align}
with
\[
\sum_u|r_{u,v}^{ab}|\leq\varepsilon_s\Xi_v^{ab},
\qquad |m_v^{ab}|\leq\varepsilon_s\Xi_v^{ab}.
\]
For a relative path estimate, also require
\eqref{eq:ad-propagated-relative-error}, or the sufficient weighted
condition \eqref{eq:ad-weighted-local-error} with $H_s\delta_s\to0$,
using $k_{u,v}=a_{u,v}^2\rho_{u,v}$.
\end{assumption}

\paragraph{Projection and dimension compatibility.}
The diagonal coefficient in \eqref{eq:wf-diag} must agree with the
projection normalization. For illustration, suppose a fresh projection
has independent centered entries of variance $\sigma_{P,u,v}^2$.
Conditional averaging over it gives the exact diagonal expression
\[
a_{u,v}^2\sigma_{P,u,v}^2
\mathbb E\langle A_{u,v}D_ug_u^a,A_{u,v}D_ug_u^b\rangle.
\]
If the gated tangent cross-covariance is isotropic,
$\mathbb E[D_ug_u^b(g_u^a)^\top D_u]
=q\mathcal J_u^{ab}I_{M_u}$, this equals
\begin{equation}
a_{u,v}^2 q\sigma_{P,u,v}^2
\operatorname{tr}(A_{u,v}^\top A_{u,v})\mathcal J_u^{ab}.
\label{eq:wf-dimension-normalization}
\end{equation}
It has the proposed coefficient $a_{u,v}^2\rho_{u,v}$ when
$q\sigma_{P,u,v}^2=1/M_u$. With standard fan-in variance
$\sigma_{P,u,v}^2=1/(q\widetilde M_{u,v})$, the coefficient instead is
$a_{u,v}^2(M_u/\widetilde M_{u,v})\rho_{u,v}$.
The two agree for shape-preserving alignment, or with a compensating
projection normalization. For a different dimension convention, the
effective local gain must be corrected before forming $\Gamma_v$ and
$\lambda_{u\mid v}$. The trace definition alone does not establish
\eqref{eq:wf-diag} for arbitrary rectangular alignments.

Independent centered projections eliminate cross-parent terms for
upstream tangents independent of those projections. This argument does
not automatically apply to the actual loss-dependent parameter-update
sources, which can depend on the same weights. Their joint moments
remain part of the update-budget reduction.

\begin{lemma}[Local weighted-fusion recursion]
\label{lem:wf-local-recursion}
Under the local relations in Assumption~\ref{ass:wf-closure},
\[
\mathcal J_v^{ab}
=\Gamma_v\sum_{u\in\mathrm{Pa}(v)}
\lambda_{u\mid v}\mathcal J_u^{ab}+e_v^{ab},
\qquad
\lambda_{u\mid v}:=\frac{a_{u,v}^2\rho_{u,v}}{\Gamma_v},
\]
where
$e_v^{ab}=\sum_u r_{u,v}^{ab}+m_v^{ab}$ and
$|e_v^{ab}|\leq2\varepsilon_s\Xi_v^{ab}$.
Thus $\gamma_v=\Gamma_v$, $\lambda_{u\mid v}\geq0$, and
$\sum_u\lambda_{u\mid v}=1$.
\end{lemma}

\begin{proof}
For a propagated tangent,
$g_v^a=\sum_u a_{u,v}P_{u,v}\widetilde g_{u\to v}^a$.
Expand its inner product with $g_v^b$, apply
\eqref{eq:wf-diag} to the diagonal terms and
\eqref{eq:wf-cross} to the off-diagonal sum, and obtain
\[
\mathcal J_v^{ab}=\sum_u a_{u,v}^2\rho_{u,v}\mathcal J_u^{ab}
+\sum_u r_{u,v}^{ab}+m_v^{ab}.
\]
Factoring the nonnegative coefficients by their positive sum
$\Gamma_v$ gives the claim, and the error bound follows by the
triangle inequality.
\end{proof}

\begin{lemma}[Weighted-fusion path expansion]
\label{lem:wf-path-expansion}
For a tangent pair injected only at $\ell$, define
\[
T_{\mathrm{wf}}(a,b):=\sum_{p:a\rightsquigarrow b}
\prod_{(u,v)\in p}\gamma_v\lambda_{u\mid v},
\]
including any explicit terminal or fixed-operator coefficients.
Then
\[
\mathcal J_{\mathrm{out}}^{12}
=T_{\mathrm{wf}}(\ell,\mathrm{out})\mathcal J_\ell^{12}
+R_\ell^{12},
\qquad
R_\ell^{12}=\sum_{w\in\mathcal D_\ell\setminus\{\ell\}}
T_{\mathrm{wf}}(w,\mathrm{out})e_w^{12}.
\]
Under the relative-error condition in Assumption~\ref{ass:wf-closure},
$R_\ell^{12}=o(T_{\mathrm{wf}}(\ell,\mathrm{out})
\sqrt{\mathcal J_\ell^{11}\mathcal J_\ell^{22}})$ for a nonzero
comparison scale.
\end{lemma}

\begin{proof}
Apply Lemma~\ref{lem:dag-path-expansion} with
$k_{u,v}=\Gamma_v\lambda_{u\mid v}$ at fusion nodes and the appropriate
coefficients elsewhere. Apply
\eqref{eq:ad-propagated-relative-error} to the explicit remainder;
Lemma~\ref{lem:ad-relative-propagation} provides a sufficient local
criterion.
\end{proof}

If the graph has only trainable fusion receiving nodes before a unit
gain terminal boundary, the path weight simplifies to
\[
\omega(p)=
\left(\prod_{(u,v)\in p}\lambda_{u\mid v}\right)
\left(\prod_{v\in p^\circ}\Gamma_v\right),
\qquad
p^\circ=(p\cap V_{\mathrm{tr}})\setminus\{\ell\}.
\]
Here the source gain is excluded and the output boundary is not
trainable. General fixed downstream operators cannot be removed simply
because the optimizer does not update them.

\paragraph{Why depth times a local absolute error is insufficient.}
An estimate relative to $\Xi_v$ does not ensure an error small relative
to $\Gamma_v\sum_u\lambda_{u\mid v}\mathcal J_u$. For example, already
in a scalar one-edge recurrence, a gain $k=\varepsilon_s^2$, source
energy one, and local error $\varepsilon_s$ satisfy a small absolute
error bound, but the error divided by the leading term is
$1/\varepsilon_s$. The weighted or explicitly propagated error
condition is therefore needed in addition to a path-length condition.

\paragraph{Conditional graph-budget conclusion.}
Under the reduced-graph and terminal conventions above,
\[
\mathcal C_{\mathrm{wf}}(G_s)
=\frac1{|V_{\mathrm{tr}}|}
\sum_{\ell\in V_{\mathrm{tr}}}\sum_{p:\ell\rightsquigarrow\mathrm{out}}
\left(\prod_{(u,v)\in p}\lambda_{u\mid v}\right)
\left(\prod_{v\in p^\circ}\Gamma_v\right)L_p^3.
\]
If, additionally, the actual SGD budget satisfies the uniform cubic
update reduction in Proposition~\ref{prop:master-formula},
Lemma~\ref{lem:conditional-path-budget} yields
\[
\bar S=\Theta(\eta^2\mathcal C_{\mathrm{wf}}),
\qquad
\eta^\star=\Theta(\mathcal C_{\mathrm{wf}}^{-1/2}),
\]
proving the revised Proposition~\ref{prop:weighted-fusion} under its
explicit assumptions.

Finally, for two branch perturbations of size $O(\eta)$,
\[
\|\delta h_1+\delta h_2\|_2^2
=\|\delta h_1\|_2^2+\|\delta h_2\|_2^2
 +2\langle\delta h_1,\delta h_2\rangle.
\]
All three terms are $O(\eta^2)$. A small off-diagonal contribution is a
joint-moment property to establish, not a consequence of retaining only
the first-order representation linearization. This remains distinct
from the independent cubic update reduction required for the
learning-rate law.

\section{Normalization and Scope}
\label{app:normalization-scope}
\label{subsec:normalization-scope}

Normalization modifies local Jacobians and may couple branches or
examples. Its incorporation into the scalar calculus is conditional
on an appropriate second-moment reduction.

\paragraph{Branch-local normalization.}
Let $\nu_{u,v}\geq0$ be a scalar overlap correction for normalization
on an incoming branch. Assume that the \emph{composite} branch map
admits the corrected diagonal coefficient
$\gamma_v\lambda_{u\mid v}\nu_{u,v}$, with accumulated closure and
cross-branch errors remaining lower order. For sum, concat, and
weighted-fusion nodes, define
\[
\bar\nu_v:=\sum_{r\in\mathrm{Pa}(v)}\lambda_{r\mid v}\nu_{r,v}>0,
\qquad
\lambda^{\mathrm{norm}}_{u\mid v}
:=\frac{\lambda_{u\mid v}\nu_{u,v}}{\bar\nu_v},
\qquad
\gamma^{\mathrm{norm}}_v:=\gamma_v\bar\nu_v.
\]
Substituting these weights and gains into
\eqref{eq:graph-coefficient} defines $\mathcal C_{\mathrm{norm}}(G)$.
If the pathwise update conditions of
Proposition~\ref{prop:master-formula} also hold for the normalized
blocks, then
\[
\eta^\star(G)
=\Theta\!\left(\mathcal C_{\mathrm{norm}}(G)^{-1/2}\right).
\]
Trainable affine normalization parameters belong to the corresponding
local block; their update contributions must also be included.

\paragraph{LayerNorm.}
For a Pre-LN residual branch, write
\[
S_v^{\mathrm{LN}}=F_v\circ N_v,
\qquad
DS_v^{\mathrm{LN}}(z)=DF_v(N_v(z))\,DN_v(z).
\]
Recompute $\beta_v^{\mathrm{LN}}$ from this complete Jacobian using
Sec.~\ref{subsec:residual-aware-sum}. If the residual closure holds,
then $\lambda_{v-1\mid v}=1$ and
$\gamma_v^{\mathrm{LN}}=1+\beta_v^{\mathrm{LN}}$.

For post-merge LayerNorm, all branch perturbations pass through the
same Jacobian $J_{N_v}:=DN_v(h_v)$ at the merged representation $h_v$.
With branch index set $\mathcal B_v$, the relevant overlaps include
\[
K_v^{b,r}:=\frac{1}{M_v}\mathbb E
\left\langle J_{N_v}\delta h_b,J_{N_v}\delta h_r\right\rangle,
\qquad b,r\in\mathcal B_v.
\]
For a residual merge, $\mathcal B_v$ includes the identity and transformed
branches even though they share one graph parent. Scalar reduction
requires suitable diagonal closure and negligible accumulated
off-diagonal terms; otherwise cross-branch overlaps must be retained.
This distinction between normalization placements is consistent with
the Pre-LN/Post-LN analysis of~\citet{xiong2020layer}.

\paragraph{BatchNorm.}
Because minibatch statistics couple examples, BatchNorm generally
requires cross-example overlaps, such as
\[
\mathcal J_v^{b,b'}(\mu_1,\mu_2)
:=\frac{1}{M_v}\mathbb E
\left\langle\partial_{\mu_1}z_b^{(v)},
\partial_{\mu_2}z_{b'}^{(v)}\right\rangle,
\qquad b,b'\in\{1,\ldots,B_{\mathrm{mb}}\}.
\]
For a residual transformed branch, let $\mathcal S_v$ denote its full
minibatch map and $\mathbf z^{(v-1)}$ the stacked input representations.
The corresponding batch-level gain is
\[
\beta_v^{\mathrm{BN}}
:=\frac{1}{B_{\mathrm{mb}}M_v}\mathbb E_{\mathbf x,\xi}
\left\|D\mathcal S_v\!\bigl(\mathbf z^{(v-1)}\bigr)^\top\xi\right\|_2^2,
\qquad
\xi\sim\mathcal N(0,I_{B_{\mathrm{mb}}M_v}).
\]
Replacing $\beta_v$ by this gain is justified only when the full
minibatch Jacobian satisfies the corresponding residual scalar
closure. Depth-dependent residual-branch attenuation under BatchNorm
\citep{de2020batch} enters through this corrected gain, rather than
through an unchanged unnormalized coefficient.

These extensions concern initialization-time closures, not a general
invariance of the coefficient to normalization. They do not establish
later-time validity, full-training optimality, or an unchanged scaling
law for adaptive optimizers and learning-rate schedules.

\section{Additional Experiments}
\label{app:more-experiments}
 
This appendix supplements the main experiments (Sec.~\ref{sec:experiments}) with three additional analyses on the concat family: (i)~a depth-only sweep at fixed window on three datasets, providing a controlled comparison between graph-aware and depth-only scaling; (ii)~the corresponding depth-scaling baselines; and (iii)~learning-rate transfer experiments that evaluate practical hyperparameter portability. Search and coefficient-estimation details are collected in Sec.~\ref{app:experiment-protocol-details}.
 
\subsection{Cross-Dataset Concat Scaling at Fixed Window}
\label{app:concat-cross-dataset}
 
The main text reports the joint CIFAR-10 depth/window sweep
(Figure~\ref{fig:1}) and summarizes a fixed-window CINIC-10 depth sweep.
Here we compare graph-aware and depth-only scaling at $W=4$ on
CIFAR-10, CIFAR-100, and CINIC-10. The depth ranges are
$L\in\{10,12,\ldots,28\}$ for CIFAR-10 and CIFAR-100, and
$L\in\{10,12,\ldots,32\}$ for CINIC-10. Each configuration uses three
seeds, giving 10, 10, and 12 configurations, respectively.
Responses are configuration means of $\log_{10}\eta^\star$, and error
bars show $\pm1$ seed SEM. Both structural fits use WLS with weights
$1/\max(\mathrm{SEM},0.02)^2$.

Table~\ref{tab:concat-cross} collects all fitted statistics.  Two patterns stand out.
 
\begin{table}[h]
\centering
\caption{Concat depth sweep ($W\!=\!4$): graph-aware vs.\ depth-only scaling across three datasets.}
\label{tab:concat-cross}
\small
\setlength{\tabcolsep}{4.5pt}
\begin{tabular}{@{}l cc cc@{}}
\toprule
& \multicolumn{2}{c}{\textbf{vs.\ }$\log_{10}\mathcal C_{\mathrm{concat}}$}
& \multicolumn{2}{c}{\textbf{vs.\ }$\log_{10}L$} \\
\cmidrule(lr){2-3}\cmidrule(lr){4-5}
\textbf{Dataset} & Slope & $R_{\mathrm w}^2$ & Slope & $R_{\mathrm w}^2$ \\
\midrule
CIFAR-10  & $-0.549$ & $0.966$ & $-1.365$ & $0.962$ \\
CIFAR-100 & $-0.543$ & $0.912$ & $-1.366$ & $0.911$ \\
CINIC-10  & $-0.590$ & $0.868$ & $-1.481$ & $0.857$ \\
\bottomrule
\end{tabular}
\end{table}
 
\paragraph{Slope stability.}
The fitted graph-aware slopes are $-0.549$, $-0.543$, and $-0.590$
on CIFAR-10, CIFAR-100, and CINIC-10, respectively. The corresponding
depth-only slopes are $-1.365$, $-1.366$, and $-1.481$.
Both descriptions show similar inverse-power trends across the three
evaluated datasets. Their different exponents reflect the use of
different structural axes for the same learning-rate observations.

\paragraph{$R_{\mathrm w}^2$ comparison.}
At fixed window, the two predictors yield similar fit quality
(e.g.\ $0.966$ vs.\ $0.962$ on CIFAR-10).
Both summarize the same depth-varying family. The joint topology sweep
in Figure~\ref{fig:1} additionally varies $W$: the concat coefficient
then distinguishes parent-window connectivity at a fixed depth.

\begin{figure}[h]
\centering
\begin{minipage}[t]{0.48\linewidth}
    \centering
    \includegraphics[width=\linewidth]{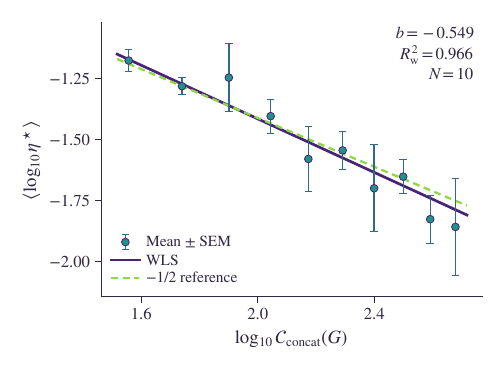}
    \caption{CIFAR-10, $W\!=\!4$: $\eta^\star$ vs.\ $\mathcal C_{\mathrm{concat}}$. Slope $-0.549$, $R_{\mathrm w}^2\!=\!0.966$.}
    \label{fig:app-concat-cifar10-A}
\end{minipage}\hfill
\begin{minipage}[t]{0.48\linewidth}
    \centering
    \includegraphics[width=\linewidth]{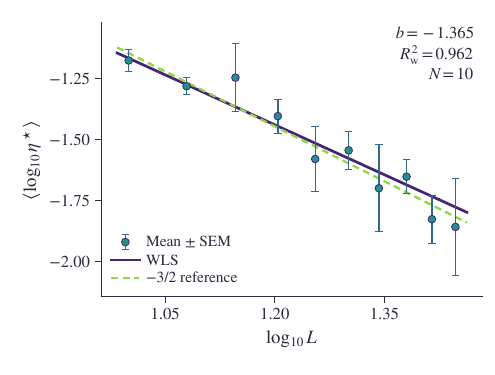}
    \caption{CIFAR-10, $W\!=\!4$: $\eta^\star$ vs.\ $L$. Slope $-1.365$, $R_{\mathrm w}^2\!=\!0.962$.}
    \label{fig:app-concat-cifar10-B}
\end{minipage}
\end{figure}

\begin{figure}[h]
\centering
\begin{minipage}[t]{0.48\linewidth}
    \centering
    \includegraphics[width=\linewidth]{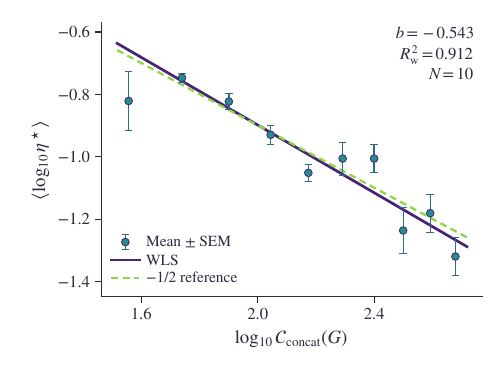}
    \caption{CIFAR-100, $W\!=\!4$: $\eta^\star$ vs.\ $\mathcal C_{\mathrm{concat}}$. Slope $-0.543$, $R_{\mathrm w}^2\!=\!0.912$.}
    \label{fig:app-concat-cifar100-A}
\end{minipage}\hfill
\begin{minipage}[t]{0.48\linewidth}
    \centering
    \includegraphics[width=\linewidth]{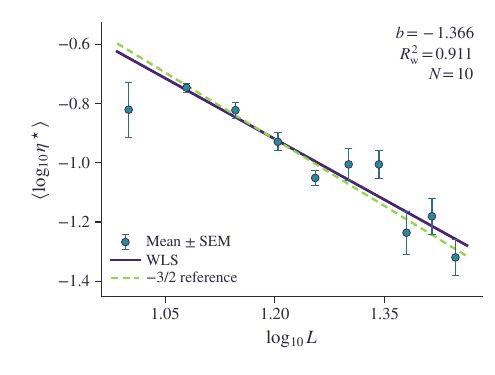}
    \caption{CIFAR-100, $W\!=\!4$: $\eta^\star$ vs.\ $L$. Slope $-1.366$, $R_{\mathrm w}^2\!=\!0.911$.}
    \label{fig:app-concat-cifar100-B}
\end{minipage}
\end{figure}

\begin{figure}[h]
\centering
\begin{minipage}[t]{0.48\linewidth}
    \centering
    \includegraphics[width=\linewidth]{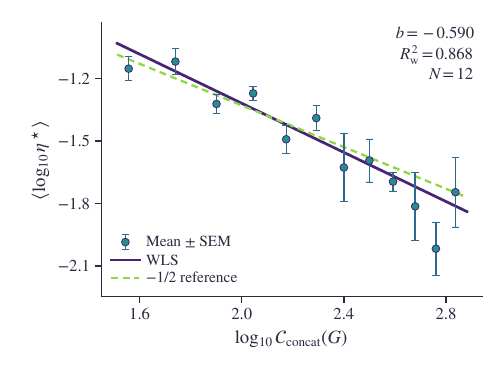}
    \caption{CINIC-10, $W\!=\!4$: $\eta^\star$ vs.\ $\mathcal C_{\mathrm{concat}}$. Slope $-0.590$, $R_{\mathrm w}^2\!=\!0.868$.}
    \label{fig:app-concat-cinic10-A}
\end{minipage}\hfill
\begin{minipage}[t]{0.48\linewidth}
    \centering
    \includegraphics[width=\linewidth]{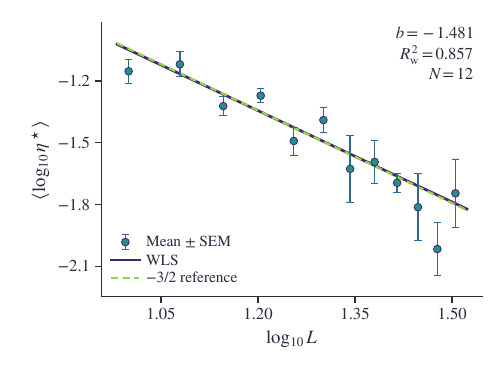}
    \caption{CINIC-10, $W\!=\!4$: $\eta^\star$ vs.\ $L$. Slope $-1.481$, $R_{\mathrm w}^2\!=\!0.857$.}
    \label{fig:app-concat-cinic10-B}
\end{minipage}
\end{figure}

Figures~\ref{fig:app-concat-cifar10-A}--\ref{fig:app-concat-cinic10-B} show the individual scaling plots.
 
\subsection{Learning-Rate Transfer from a Single Anchor}
\label{app:concat-transfer}
 
We calibrate each transfer rule at anchor depth $L=16$ and predict
learning rates at the other depths, with the window fixed at $W=4$.
We compare three transfer strategies:

\begin{enumerate}
    \item \textbf{Constant}: reuse $\eta^\star(L\!=\!16)$ at all depths.
    \item \textbf{Depth rule} $L^{-3/2}$: rescale by $({L}/{16})^{-3/2}$.
    \item \textbf{Graph rule} $\mathcal C_{\mathrm{concat}}^{-1/2}$: rescale by $\bigl({\mathcal C_{\mathrm{concat}}(L)}/{\mathcal C_{\mathrm{concat}}(16)}\bigr)^{-1/2}$.
\end{enumerate}
 
The anchor is the configuration mean of $\log_{10}\eta^\star$ at
$L=16$. Each prediction is compared with the corresponding configuration
mean log learning rate. Table~\ref{tab:transfer} reports unweighted RMSE
over all non-anchor depths: nine on CIFAR-10 and CIFAR-100, and eleven
on CINIC-10.
 
\begin{table}[h]
\centering
\caption{Transfer RMSE ($\log_{10}\eta^\star$) from anchor $L\!=\!16$.  Lower is better.}
\label{tab:transfer}
\small
\begin{tabular}{@{}lccc@{}}
\toprule
\textbf{Dataset} & Constant & $L^{-3/2}$ & $\mathcal C_{\mathrm{concat}}^{-1/2}$ \\
\midrule
CIFAR-10 & $0.274$ & $\mathbf{0.076}$ & $0.092$ \\
CIFAR-100 & $0.209$ & $0.088$ & $\mathbf{0.073}$ \\
CINIC-10 & $0.380$ & $\mathbf{0.153}$ & $0.172$ \\
\bottomrule
\end{tabular}
\end{table}
 
Both scaling rules reduce RMSE relative to the constant baseline.
The depth rule gives lower RMSE on CIFAR-10 and CINIC-10, while the
graph rule gives lower RMSE on CIFAR-100. At fixed $W$, the graph
coefficient varies with depth. When $W$ also varies, it additionally
records parent connectivity, as in Figure~\ref{fig:1}.

\begin{figure}[h]
\centering
\begin{minipage}[t]{0.32\linewidth}
    \centering
    \includegraphics[width=\linewidth]{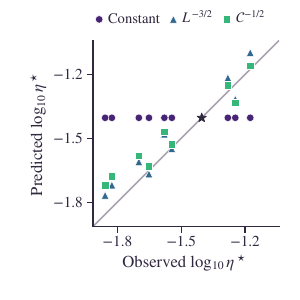}
    \caption{Transfer, CIFAR-10.}
    \label{fig:app-transfer-cifar10}
\end{minipage}\hfill
\begin{minipage}[t]{0.32\linewidth}
    \centering
    \includegraphics[width=\linewidth]{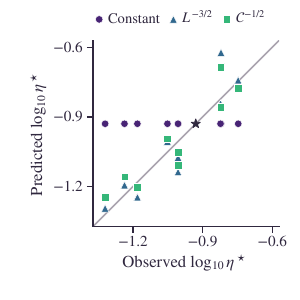}
    \caption{Transfer, CIFAR-100.}
    \label{fig:app-transfer-cifar100}
\end{minipage}\hfill
\begin{minipage}[t]{0.32\linewidth}
    \centering
    \includegraphics[width=\linewidth]{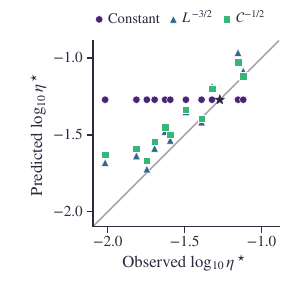}
    \caption{Transfer, CINIC-10.}
    \label{fig:app-transfer-cinic10}
\end{minipage}
\end{figure}

Figures~\ref{fig:app-transfer-cifar10}--\ref{fig:app-transfer-cinic10} show the predicted-vs-observed scatter plots.  Stars mark the $L=16$ calibration configurations. Points closer to the $y\!=\!x$ diagonal indicate better transfer.
 
\clearpage

\subsection{Experimental Search and Fitting Details}
\label{app:experiment-protocol-details}

This subsection collects the search budgets and coefficient-estimation
protocols used in Sec.~\ref{sec:experiments}. A configuration--seed
search evaluates candidate learning rates for one architecture
configuration and one random seed.

Table~\ref{tab:lr-search-details}
collects the searches used for the main experiments. An epoch denotes a
complete pass through the training set; a minibatch-limited search stops
after the stated number of minibatches. Learning rates are selected using
training loss, with the refinement procedures specified below.

\begin{center}
\begin{minipage}{\linewidth}
\captionsetup{hypcap=false,skip=4pt}
\captionof{table}{Learning-rate searches and per-candidate training budgets.}
\label{tab:lr-search-details}
\begingroup
\footnotesize
\setlength{\tabcolsep}{3pt}
\renewcommand{\arraystretch}{1.15}
\begin{tabular}{@{}>{\raggedright\arraybackslash}p{.19\linewidth}
                    >{\raggedright\arraybackslash}p{.16\linewidth}
                    >{\raggedright\arraybackslash}p{.32\linewidth}
                    >{\raggedright\arraybackslash}p{.25\linewidth}@{}}
\toprule
Experiment & Configs./searches & Candidate learning rates & Budget per candidate \\
\midrule
Concat, joint $L,W$ & $14/42$ & 20--40; configuration-specific grids & One epoch \\
Concat, longer windows & $4/12$ per budget & 40 log-spaced rates in $[10^{-4},0.1]$ & Two, three, or four epochs \\
Residual, one epoch & $25/75$ & 50 log-spaced rates in $[10^{-5},5\!\times\!10^{-3}]$ & One epoch \\
Residual, two epochs & $15/45$ & 40 log-spaced rates in $[10^{-5},5\!\times\!10^{-3}]$ & Two epochs \\
Weighted fusion & $21/60$ & 25 coarse rates in $[10^{-4},10]$; 13 local/guard rates & 40 minibatches for coarse screening; one epoch for the final grid \\
Image Conformer and CoAtNet-style & $5/15$ each & 80 log-spaced rates in $[10^{-4},10]$ & One epoch \\
Conformer-Lite & $5/15$ & 25 log-spaced rates in $[10^{-5},0.1]$ & Eight minibatches \\
AG News causal LM & $12/36$ & 40 coarse rates in $[10^{-4},3]$ and 15 local rates; 54 distinct candidates & 500 SGD steps \\
\bottomrule
\end{tabular}
\endgroup
\end{minipage}
\end{center}

\paragraph{Grid selection and refinement.}
The joint concat, longer-window concat, and one-epoch residual results
use the best recorded grid rate. The longer-window concat comparison
uses the common configuration set $W=4$, $L\in\{12,16,20,24\}$ and three seeds per
configuration at each budget. The two-epoch residual and the three
hybrid-vision results use local quadratic fits of training loss against
$\log_{10}\eta$ around the grid optimum, retaining the grid rate when
the neighboring candidates do not support a valid refinement. These
vision and residual refinements use three neighboring candidates.
For AG News, selection uses the mean training loss over the final 50
of the 500 steps. Its fine grid spans $\pm0.18$ decades around the
coarse optimum; the reported rate is an evaluated grid candidate,
without quadratic interpolation.

\paragraph{Fusion search and repetitions.}
The fusion fine grid has 11 rates spanning $\pm0.35$ decades around
the coarse optimum, supplemented by the three best coarse candidates.
Deduplication gives 13 rates in every reported search, each evaluated
for one complete epoch. Where valid, the final rate is refined by a
quadratic fit using up to five nearby finite-loss candidates in
$\log_{10}\eta$. Of the 21 configurations, 19 have three seeds;
$(T,\alpha)=(2,0.1)$ has two and $(7,0.1)$ has one, giving 60 searches.

\paragraph{Coefficient construction.}
For the vision concat families and AG News concat-convolutional model,
$\mathcal C_{\mathrm{concat}}$ is computed directly from the architecture
graph with width-proportional edge weights. The weighted-fusion predictor
is likewise computed from the architecture and merge amplitudes.
Conformer-Lite uses its architecture-graph coefficient, retaining the
internal convolutional and attention branches, their fixed branch masses
and path lengths, and the $L^{-1/2}$ residual scale. These predictors do
not require data-based Jacobian-gain estimation.

\paragraph{Initialization-time gain measurement.}
Each residual sweep uses its own gains and coefficients per configuration
and seed (64 inputs, two probes, probe seed 12345). In the one-epoch
sweep, we estimate $\beta_v$ in evaluation mode by averaging normalized
squared vector--Jacobian-product norms over the first 64 images of the
first shuffled CIFAR-10 training batch (size 128) and two independent
standard Gaussian probes per input.
Image Conformer and CoAtNet-style instead use the first 32 CIFAR-10
test images in a single unshuffled batch, evaluation mode, and four
Rademacher probes per internal residual subblock. Their coefficients
use the measured gain of the complete residual map, including the
identity shortcut and its mixed contribution with the transformed
branch, rather than replacing this gain by $1+\beta_v$.

\paragraph{Aggregation across initialization seeds.}
For measured coefficients, we first construct $\mathcal C_s$ separately
for each initialization seed $s$. The residual scaling fit uses
$\operatorname{mean}_s(\log_{10}\mathcal C_s)$, whereas the Image
Conformer and CoAtNet-style fits use
$\log_{10}(\operatorname{mean}_s\mathcal C_s)$.
Architecture-only coefficients are seed-independent. The residual
predictor comparison in Figure~\ref{fig:residual_chen} uses
$(\operatorname{mean}_s\mathcal C_s)^{-1/2}$ and the arithmetic seed mean
of the selected learning rate in the original learning-rate scale.

\paragraph{Response aggregation and regression.}
Scaling responses are seed means of $\log_{10}\eta^\star$.
For $n\geq2$ seeds, error bars show one SEM, computed as the sample
standard deviation divided by $\sqrt n$; a single-seed observation
has no estimated SEM. Residual and hybrid-vision fits use inverse-variance
WLS; CIFAR-10 concat and AG News use
$1/\max(\mathrm{SEM},0.02)^2$. Weighted fusion uses unweighted OLS.
Each family has its own fitted intercept. Where shown, fixed-slope $-1/2$
reference lines use the same regression weights as the corresponding
fits. The predictor comparison in Figure~\ref{fig:residual_chen}
instead fits one multiplicative constant per predictor in the original
learning-rate scale, with equal configuration weights.


\newpage
\section*{NeurIPS Paper Checklist}

\begin{enumerate}

\item {\bf Claims}
    \item[] Question: Do the main claims made in the abstract and introduction accurately reflect the paper's contributions and scope?
    \item[] Answer: \answerYes{} 
    \item[] Justification: The abstract and introduction state the merge-aware graph view and its main claims, while Secs.~4--5 provide the corresponding theoretical laws and experimental validation.

\item {\bf Limitations}
    \item[] Question: Does the paper discuss the limitations of the work performed by the authors?
    \item[] Answer: \answerYes{} 
    \item[] Justification: Section~\ref{sec:limitations} discusses the first-step theory, short training windows, measured Jacobian gains, and the scope of the normalization and optimizer extensions. Section~\ref{subsec:weighted-fusion} explains the closure required for weighted fusion.

\item {\bf Theory assumptions and proofs}
    \item[] Question: For each theoretical result, does the paper provide the full set of assumptions and a complete (and correct) proof?
    \item[] Answer: \answerYes{} 
    \item[] Justification: Section~\ref{sec:merge-calculus} and Appendices~A--E state the closure assumptions and give conditional derivations. Appendix~\ref{app:conditional-cubic-reduction} states the separate cubic first-step update-budget assumption.

    \item {\bf Experimental result reproducibility}
    \item[] Question: Does the paper fully disclose all the information needed to reproduce the main experimental results of the paper to the extent that it affects the main claims and/or conclusions of the paper (regardless of whether the code and data are provided or not)?
    \item[] Answer: \answerNo{} 
    \item[] Justification: Section~\ref{sec:experiments} and Appendix~\ref{app:experiment-protocol-details} describe the architecture sweeps, learning-rate searches, coefficient estimation, and fitting. Full reproduction of the training runs additionally requires run-specific training and data-processing settings.

\item {\bf Open access to data and code}
    \item[] Question: Does the paper provide open access to the data and code, with sufficient instructions to faithfully reproduce the main experimental results, as described in supplemental material?
    \item[] Answer: \answerNo{} 
    \item[] Justification: The paper identifies the datasets and describes the search and fitting protocols. A public link to a complete replication package is not included in this manuscript.

\item {\bf Experimental setting/details}
    \item[] Question: Does the paper specify all the training and test details (e.g., data splits, hyperparameters, how they were chosen, type of optimizer) necessary to understand the results?
    \item[] Answer: \answerYes{} 
    \item[] Justification: Section~\ref{sec:experiments} specifies the datasets, model families, architecture sweeps, and training budgets. Appendix~\ref{app:experiment-protocol-details} details learning-rate selection, gain measurements, and fitting.

\item {\bf Experiment statistical significance}
    \item[] Question: Does the paper report error bars suitably and correctly defined or other appropriate information about the statistical significance of the experiments?
    \item[] Answer: \answerYes{} 
    \item[] Justification: The scaling plots report one standard error of the mean across seeds where estimable. Appendix~\ref{app:experiment-protocol-details} defines the error bars, gives the fusion seed counts, and specifies the regression method for each experiment.

\item {\bf Experiments compute resources}
    \item[] Question: For each experiment, does the paper provide sufficient information on the computer resources (type of compute workers, memory, time of execution) needed to reproduce the experiments?
    \item[] Answer: \answerNo{} 
    \item[] Justification: Appendix~\ref{app:experiment-protocol-details} reports candidate counts and training budgets. Hardware, memory, and execution-time requirements are incompletely documented across experiments.
    
\item {\bf Code of ethics}
    \item[] Question: Does the research conducted in the paper conform, in every respect, with the NeurIPS Code of Ethics \url{https://neurips.cc/public/EthicsGuidelines}?
    \item[] Answer: \answerYes{} 
    \item[] Justification: The work uses public datasets and controlled architecture sweeps, does not involve human subjects or sensitive data, and follows the NeurIPS Code of Ethics.

\item {\bf Broader impacts}
    \item[] Question: Does the paper discuss both potential positive societal impacts and negative societal impacts of the work performed?
    \item[] Answer: \answerNo{} 
    \item[] Justification: The paper discusses the potential to reduce repeated learning-rate searches. Its scope is early-training scaling in controlled experiments.
    
\item {\bf Safeguards}
    \item[] Question: Does the paper describe safeguards that have been put in place for responsible release of data or models that have a high risk for misuse (e.g., pre-trained language models, image generators, or scraped datasets)?
    \item[] Answer: \answerNA{} 
    \item[] Justification: The work does not release high-risk pretrained models, generative systems, scraped datasets, or other assets that are likely to enable direct misuse.

\item {\bf Licenses for existing assets}
    \item[] Question: Are the creators or original owners of assets (e.g., code, data, models), used in the paper, properly credited and are the license and terms of use explicitly mentioned and properly respected?
    \item[] Answer: \answerNo{} 
    \item[] Justification: The paper names the datasets and cites the relevant model architectures. Full source attributions and license terms for the experimental assets remain to be documented.

\item {\bf New assets}
    \item[] Question: Are new assets introduced in the paper well documented and is the documentation provided alongside the assets?
    \item[] Answer: \answerNA{} 
    \item[] Justification: The paper reports a method and experiments on existing datasets. The accompanying material documented in the manuscript consists of the technical and experimental appendices.

\item {\bf Crowdsourcing and research with human subjects}
    \item[] Question: For crowdsourcing experiments and research with human subjects, does the paper include the full text of instructions given to participants and screenshots, if applicable, as well as details about compensation (if any)? 
    \item[] Answer: \answerNA{} 
    \item[] Justification: The work does not involve crowdsourcing, user studies, annotators, or any research with human subjects.

\item {\bf Institutional review board (IRB) approvals or equivalent for research with human subjects}
    \item[] Question: Does the paper describe potential risks incurred by study participants, whether such risks were disclosed to the subjects, and whether Institutional Review Board (IRB) approvals (or an equivalent approval/review based on the requirements of your country or institution) were obtained?
    \item[] Answer: \answerNA{} 
    \item[] Justification: The work does not involve crowdsourcing or human-subject research, so IRB or equivalent approval is not applicable.

\item {\bf Declaration of LLM usage}
    \item[] Question: Does the paper describe the usage of LLMs if it is an important, original, or non-standard component of the core methods in this research? Note that if the LLM is used only for writing, editing, or formatting purposes and does \emph{not} impact the core methodology, scientific rigor, or originality of the research, declaration is not required.
    \item[] Answer: \answerNA{} 
    \item[] Justification: LLMs are not used as an important, original, or non-standard component of the core methodology or experiments.

\end{enumerate}

\end{document}